\documentclass[10pt,twocolumn,letterpaper]{article}
\pdfoutput=1
\usepackage[T1]{fontenc}
\usepackage[utf8]{inputenc}
\usepackage{newtxtext}
\usepackage{microtype}
\usepackage[letterpaper,top=0.88in,bottom=0.92in,left=0.80in,right=0.80in,columnsep=0.26in]{geometry}
\usepackage{graphicx}
\usepackage{booktabs}
\usepackage{amsmath,amssymb,amsthm}
\usepackage{mathtools}
\usepackage{stfloats}
\usepackage{float}
\usepackage{placeins}
\usepackage{xcolor}
\usepackage{tabularx}
\usepackage{algorithm}
\usepackage{algorithmic}
\usepackage[round,authoryear]{natbib}
\usepackage[font=small,labelfont=bf]{caption}
\usepackage{titlesec}
\usepackage{url}
\usepackage[colorlinks=true,linkcolor=blue!55!black,citecolor=blue!55!black,urlcolor=blue!60!black]{hyperref}

\hypersetup{
  pdftitle={STANCE: Contact-Routed World Models for Differentiable Humanoid Control},
  pdfauthor={Xiaolei Chu, Guanren Zhou, Ziqi Wang, Khalid Mosalam}
}

\titleformat{\section}{\large\bfseries}{\thesection}{0.7em}{}
\titlespacing*{\section}{0pt}{1.8ex plus 0.4ex minus 0.2ex}{0.9ex plus 0.2ex}
\titleformat{\subsection}{\normalsize\bfseries}{\thesubsection}{0.6em}{}
\titlespacing*{\subsection}{0pt}{1.4ex plus 0.3ex minus 0.2ex}{0.6ex plus 0.1ex}
\titlespacing*{\paragraph}{0pt}{0.9ex plus 0.2ex minus 0.1ex}{0.7em}
\newtheorem{remark}{Remark}
\newcommand{\R}{\mathbb{R}}
\newcommand{\E}{\mathbb{E}}
\newcommand{\norm}[1]{\left\lVert #1\right\rVert}

\begin{document}
\twocolumn[
\begin{center}
  \vspace*{2pt}
  {\LARGE\bfseries STANCE: Contact-Routed World Models\\[3pt] for Differentiable Humanoid Control\par}
  \vspace{11pt}
  {\large
    Xiaolei Chu \hspace{1.6em}
    Guanren Zhou \hspace{1.6em}
    Ziqi Wang \hspace{1.6em}
    Khalid Mosalam\par}
  \vspace{5pt}
  {\normalsize University of California, Berkeley\par}
  \vspace{2pt}
  {\small \texttt{\{xiaoleichu, guanren\_zhou, ziqiwang, mosalam\}@berkeley.edu}\par}
  \vspace{4pt}
  {\small
    \href{https://xiaoleic.github.io/stance/}{\raisebox{-0.22ex}{\includegraphics[height=1.12em]{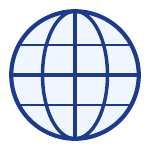}}\hspace{0.32em}\texttt{Project Page}}
    \hspace{1.8em}
    \href{https://github.com/XiaoleiC/stance}{\raisebox{-0.22ex}{\includegraphics[height=1.12em]{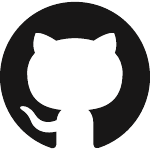}}\hspace{0.32em}\texttt{GitHub}}
    \hspace{1.8em}
    \href{https://huggingface.co/datasets/xiaoleichu/stance}{\raisebox{-0.24ex}{\includegraphics[height=1.16em]{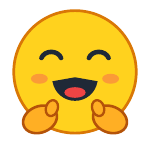}}\hspace{0.32em}\texttt{Models \& Data}}\par}
  \vspace{7pt}
  \begin{minipage}{0.92\textwidth}
    \small
    \noindent\textbf{Abstract.}\hspace{0.5em}Differentiable world models promise sample-efficient humanoid control, yet stiff analytical contacts trigger stick-slip gradient spikes. Outside massive fixed-surface simulation, learned models, even grey-box rigid-body hybrids, instead suffer gradient exploitation: policies score high in imagination yet collapse in execution. A key structural cause is the unactuated floating base, whose momentum changes only via gravity and ground contacts. Because black-box networks and existing grey-box hybrids decouple base forces from supporting limbs, gradients outside visited states invent virtual pelvis forces or unphysical leg loads. We therefore propose STANCE, a contact-routed world model restricting internal residuals to actuated joints and external forces to ground-contact sites. Site forces decay smoothly in air, push only upward, and obey surface friction, coupling base momentum to stance limbs without stick-slip spikes. Across MuJoCo and Drake, STANCE curbs low-data exploitation over unconstrained networks, ensembles, post-hoc projections, and analytical contacts, reaching target multi-clip accuracy in half the samples and comparable wall-clock time. Controlled replay scaling further shows that while closed-loop recovery rollouts stabilize unconstrained models on a visited flat surface, varied-friction training still fails on unseen ice, where zero-data adaptation requires an analytical friction cone. Finally, STANCE resists collapse when fine-tuning on one minute of dynamics-shifted data and supports dynamic-kick rollouts, zero-data stiffness edits, and cross-gait generalization on offline real-humanoid logs.
  \end{minipage}
  \vspace{4pt}
\end{center}
]
\section{Introduction}
Differentiable world models optimize policies directly via multi-step dynamics gradients rather than model-free trial and error \citep{xu2022shac,wu2023daydreamer,georgiev2024ahac,georgiev2025pwm}, yet humanoid control exposes a sharp tension. Differentiating through stiff analytical contacts triggers stick-slip gradient spikes \citep{werling2021nimble,suh2022differentiable}, whereas learned models risk gradient exploitation, scoring high in imagination while collapsing in execution \citep{kurutach2018metrpo,janner2019mbpo}. Massive parallel simulation can suppress exploitation on one flat surface with $10^8$ steps \citep{liao2026supermimic}, yet practical deployment also demands reliable gradients outside dense coverage, such as learning in high-accuracy contact solvers, fine-tuning from brief shifted-dynamics logs, or extrapolating to slippery surfaces. Grey-box hybrids with lumped force residuals work well under model-free actor-critic updates \citep{levy2025ssrl,huang2026lift}, yet under first-order backpropagation through time (BPTT) still suffer floating-base exploitation (\S\ref{sec:small}), while uncertainty ensembles multiply compute without enforcing contact mechanics \citep{chua2018pets,yu2020mopo,li2025rwmu}.\looseness=-1

Why do lumped-wrench hybrids and stiff analytical contacts both struggle under BPTT, and when does data alone suffice? Under first-order optimization, reliability hinges on whether unactuated coordinates expose unphysical shortcuts outside visited states. Because a humanoid's floating pelvis has no direct actuators, whole-body momentum changes physically only via gravity and ground contacts. Next-state MLPs \citep{xu2025nerd,liao2026supermimic} and lumped-wrench hybrids decouple pelvis forces from supporting limbs, letting gradients invent virtual pelvis moments or unphysical leg loads, while splitting a 6D pelvis wrench across contact sites post hoc is underdetermined. Reliable BPTT instead requires \emph{local per-site contact routing} coupling pelvis momentum and leg torques via site Jacobians, paired with \emph{smooth neural contact heads} averaging stick-slip transients while decaying in air, pushing upward, and obeying Coulomb friction.

\begin{figure*}[!t]
\centering\includegraphics[width=\textwidth]{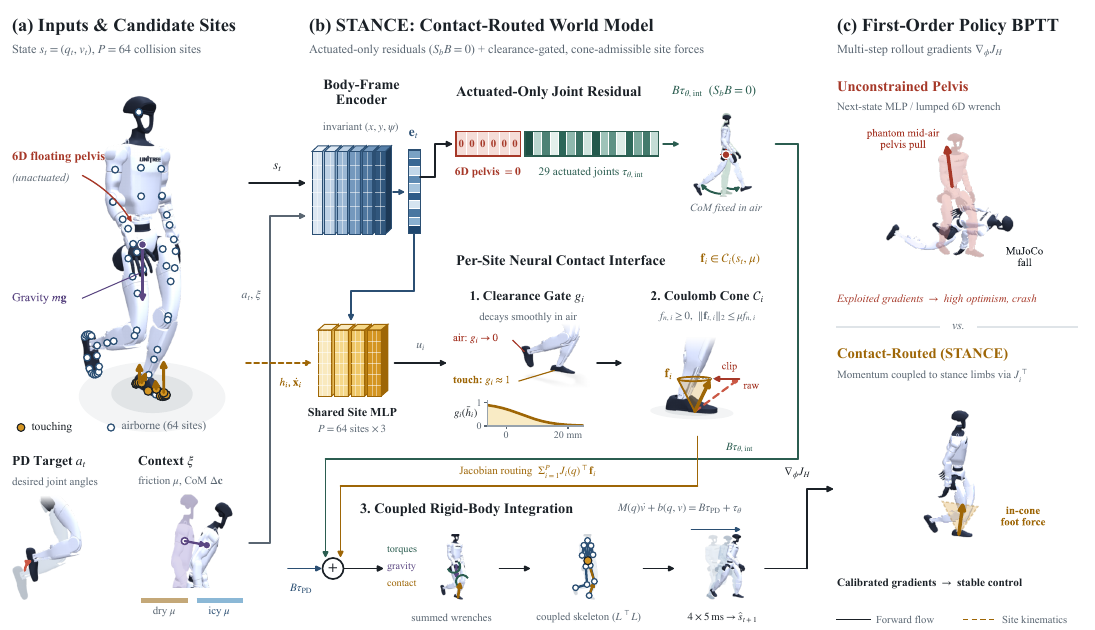}
\caption{\textbf{Contact-routed world modeling for first-order optimization.} \textbf{(a)} Inputs (robot state, joint command, physical context) and 64 candidate contact sites across the body (unactuated 6D pelvis), separating touching (filled) from airborne (hollow) sites. \textbf{(b)} STANCE zeros all six pelvis rows of internal residuals, routing smooth neural site forces through clearance gating (decaying in air), normal unilaterality, and Coulomb friction cones before coupled rigid-body integration. \textbf{(c)} Unconstrained-pelvis baselines invent unphysical base wrenches under BPTT and fall in execution, whereas STANCE couples momentum changes to local ground reactions.}
\label{fig:concept}
\end{figure*}

We introduce \textbf{STANCE} (\textbf{S}tructured \textbf{T}orque \textbf{a}nd \textbf{N}ewtonian \textbf{C}ontact \textbf{E}ngine), a contact-routed world model (Figure~\ref{fig:concept}) restricting internal residuals to actuated joints and routing external forces through ground-contact sites. Across MuJoCo and Drake, bipedal and quadrupedal morphologies, and public Unitree G1 logs, we make three contributions:
\begin{itemize}
\item \textbf{Contact-routed world modeling (\S\S\ref{sec:method}--\ref{sec:experiments}):} Curbing floating-base exploitation under BPTT requires per-site Jacobian routing rather than lumped wrenches or post-hoc projections, while smooth $20\text{ ms}$ neural heads avoid stick-slip spikes. STANCE learns from $10^5\text{--}10^6$ steps across MuJoCo and Drake and reaches target 40-clip tracking accuracy in half the simulator transitions and comparable wall-clock time.
\item \textbf{When data suffices vs.\ when structure is required (\S\S\ref{sec:scale}--\ref{sec:friction}):} Across five orders of magnitude of replay, closed-loop recovery rollouts, rather than dataset size alone, stabilize unconstrained MLPs on a visited flat surface, as four-leg stability does on dry quadrupeds. Extrapolating below training friction to unseen ice still requires an analytical Coulomb cone.
\item \textbf{Small-sample fine-tuning and offline G1 validation (\S\ref{sec:boundaries}):} STANCE resists policy collapse on one minute of dynamics-shifted trajectories across engines. On public Unitree G1 logs, it improves zero-shot kick rollouts, enables zero-data PD-stiffness edits, and lowers unseen-gait error after $60\text{ s}$ walking adaptation.
\end{itemize}
\section{Related Work}
\paragraph{Differentiable contact simulators and learned world models.}
Policy optimization through analytical differentiable simulators is far more sample-efficient than model-free RL, yet stiff stick-slip transitions trigger severe gradient spikes unless contacts are softened with smooth surrogates \citep{freeman2021brax,howell2022dojo,schwarke2025deployable,paulus2026diffmjx} or tamed via per-sample median gradient clipping inside an exact simulator \citep{lu2026nablamimic}. While $\nabla\text{Mimic}$ \citep{lu2026nablamimic} differentiates MuJoCo's known analytical contact solver directly for simulation tracking, real-world adaptation requires learning unknown dynamics from trajectory logs where true contact parameters are unavailable. Learned next-state world models infer transitions directly from data and scale flat-ground tracking to $10^8$ steps \citep{fussell2021supertrack,yao2022controlvae,liao2026supermimic}, with concurrent work capping rollout gradients inside learned trackers \citep{yu2026taming}, yet unconstrained predictors remain vulnerable to floating-base exploitation outside densely visited states. Short rollouts, balanced replay, and ensembles curb exploitation statistically without enforcing contact mechanics \citep{janner2019mbpo,ball2023rlpd,li2025rwm}, while latent models evolve abstract embeddings without physical coordinates for parameter edits \citep{hansen2024tdmpc2,hafner2025dreamerv3}. STANCE instead learns dynamics from data in explicit rigid-body coordinates, routing smooth neural site forces to block floating-base shortcuts while supporting parameter edits.\looseness=-1

\paragraph{Grey-box mechanics and contact parameterizations.}
Hybrid models pair rigid-body mechanics with learned residuals, differing in where forces enter \citep{ajay2018augmenting,lutter2019delan,shi2019neurallander,heiden2021neuralsim,ren2023diffmimic}. Actuator-residual networks model motor errors inside non-differentiable simulators \citep{hwangbo2019actuatornet,he2025asap} or atop analytical contact solvers \citep{fey2026contactuan}, leaving base contact forces fixed, while complementarity models differentiate through contact QP solvers \citep{pfrommer2021contactnets,bianchini2023simultaneous}. Semi-structured grey-box models pair rigid-body priors with history-conditioned ensembles of lumped external wrenches under model-free actor-critic updates on quadrupeds \citep{levy2025ssrl} and humanoids \citep{huang2026lift}. Under first-order BPTT on an underactuated biped, however, a lumped 6D base wrench decouples pelvis momentum from stance limbs and exposes virtual root forces \citep{yuan2020rfc}. Concurrent work DynaMimic \citep{xing2026dynamimic} predicts 6D contact wrenches at pre-selected support links plus regularized residual generalized forces under simulator ground-truth wrench supervision ($\mathcal{L}_{\mathrm{wrench}}$). STANCE instead zeros all six unactuated pelvis residual rows structurally ($S_b B = 0$) and routes clearance-gated 3D point forces across geometric collision sites via $J_i^\top$, bounding center-of-pressure moments by physical lever arms and learning purely from state transitions without privileged force labels.\looseness=-1
\section{Contact-Routed World Models}
\label{sec:method}
\subsection{Problem Setup and Floating-Base Underactuation}
A floating-base legged robot has configuration $q \in \mathcal{Q}$ with 3D pelvis position, unit quaternion, and $n$ joint angles, generalized velocity $v \in \R^{6+n}$, joint target $a \in \R^n$, and physical context $\xi$ containing surface friction $\mu$, torso CoM shift $\Delta\mathbf{c}$, and joint offsets $\Delta q_0$. State $s_t = (q_t, v_t)$ evolves under $s_{t+1} = F(s_t, a_t; \xi)$, approximated by differentiable model $\widehat{F}_\theta(s_t, a_t; \xi)$. For policy $\pi(o_t)$ with normalized $H$-step return $J_H(\pi; F) = \E[\sum_{t=0}^{H-1}\gamma^t r(s_t,a_t)] / \sum_{t=0}^{H-1}\gamma^t$, return overestimation is measured by the \emph{optimism gap}:
\begin{equation}
G_H(\pi, \theta) = J_H(\pi; \widehat{F}_\theta) - J_H(\pi; F).
\label{eq:gap}
\end{equation}
Articulated rigid-body dynamics satisfy
\begin{equation}
M(q; \xi)\dot{v} + b(q, v; \xi) = B\tau_{\mathrm{PD}}(q, v, a; \xi) + \tau_\theta(s, a; \xi),
\label{eq:dyn}
\end{equation}
with mass matrix $M(q;\xi) \succ 0$, Coriolis and gravity bias $b(q,v;\xi)$, torque-limited PD motor law $\tau_{\mathrm{PD}}$, and $B = [0_{n\times 6},\, I_n]^\top$ leaving six base rows unactuated. Total mass $m$, CoM $\mathbf{c}$, and centroidal angular momentum $\mathbf{L}_c$ change solely via gravity $\mathbf{g}$ and external contact forces $\{\mathbf{f}_i\}_{i=1}^P$ at sites $\{\mathbf{x}_i(q)\}_{i=1}^P$:
\begin{equation}
m\ddot{\mathbf{c}} = m\mathbf{g} + \sum_{i=1}^P \mathbf{f}_i, \quad \dot{\mathbf{L}}_c = \sum_{i=1}^P \bigl(\mathbf{x}_i(q) - \mathbf{c}(q;\xi)\bigr) \times \mathbf{f}_i.
\label{eq:momentum}
\end{equation}
Using manifold addition $\oplus$, \textbf{next-state MLPs} \citep{xu2025nerd,liao2026supermimic} predict $\widehat{s}_{t+1} = s_t \oplus \Delta_\theta(s_t, a_t; \xi)$ without conserving momentum, while a \textbf{lumped base-wrench residual} (a controlled grey-box ablation sharing $M, b,$ and $B\tau_{\mathrm{PD}}$ without history encoding or ensembles; cf.\ \citealp{levy2025ssrl,huang2026lift}) predicts unconstrained 6D base wrenches $S_b \tau_\theta$ with $S_b = [I_6, 0_{6\times n}]$ that bypass supporting stance limbs.\looseness=-1

\subsection{STANCE: Per-Site Neural Contact Interface}
\textbf{STANCE} decomposes $\tau_\theta$ into bounded internal joint residuals $\tau_{\theta,\mathrm{int}} \in \R^n$ with $S_b B = 0$ and step-averaged ground reaction forces across $P$ candidate contact sites:
\begin{equation}
\tau_\theta(s, a; \xi) = \sum_{i=1}^{P} J_i(q)^\top R_z(\psi)\bigl[\mathbf{f}_{t,i}^\top,\, f_{n,i}\bigr]^\top + B\tau_{\theta,\mathrm{int}},
\label{eq:structure}
\end{equation}
where site Jacobian $J_i(q) = \partial \dot{\mathbf{x}}_i / \partial v \in \R^{3\times(6+n)}$ couples each force into base momentum and supporting limbs, and $R_z(\psi) \in \mathrm{SO}(3)$ rotates heading-frame tangential $\mathbf{f}_{t,i} \in \R^2$ and upward normal $f_{n,i} \in \R$ forces to world coordinates. Removing $(x,y)$ and yaw $\psi$, a body-frame trunk maps state, $a$, and $\xi$ to a bounded joint head in Appendix~\ref{app:proof} and a shared site MLP over site embeddings, offsets, velocities, and clearances $h_i(q) = z_i(q) - r_i$ for site height $z_i$ and radius $r_i$. Each site head outputs logits $(u_{t,i}, u_{n,i})$ for smooth $\Delta t = 20\text{ ms}$ step-averaged forces without substep mode switching. Look-ahead clearance gating with threshold $d_0$ and transition width $w$ defines\looseness=-1
\begin{equation}
\bar{h}_i = \min(h_i,\, h_i + \dot{z}_i \Delta t), \quad g_i(s) = \sigma\!\left(\frac{d_0 - \bar{h}_i}{w}\right),
\label{eq:gate}
\end{equation}
and the Coulomb cone map with scale $f_s$, cap $f_{\max}$, near-zero bias $-4$, and $\epsilon = 10^{-6}\text{ N}$ yield
\begin{equation}
\begin{aligned}
f_{n,i} &= g_i(s) f_{\max} \tanh\!\bigl(f_s\operatorname{softplus}(u_{n,i} - 4)/f_{\max}\bigr),\\
\mathbf{f}_{t,i} &= g_i(s) f_s u_{t,i} \min\!\left(1,\, \frac{\mu f_{n,i}}{\norm{g_i(s) f_s u_{t,i}}_2 + \epsilon}\right),
\end{aligned}
\label{eq:cone_map}
\end{equation}
confining site forces to $\mathcal{C}_i(s,\mu) =\allowbreak \{(\tilde{\mathbf{f}}_t, \tilde{f}_n) :\allowbreak 0 \le\allowbreak \tilde{f}_n \le\allowbreak g_i(s)f_{\max},\allowbreak \|\tilde{\mathbf{f}}_t\|_2 \le\allowbreak \mu\tilde{f}_n\}$ and base wrenches to $\mathcal{W}_b(s, \mu) =\allowbreak \bigl\{\sum_{i=1}^P S_b J_i(q)^\top R_z(\psi)\tilde{\mathbf{f}}_i :\allowbreak \tilde{\mathbf{f}}_i \in \mathcal{C}_i(s, \mu)\bigr\} \subset \R^6$.

\begin{figure*}[!t]
\centering\includegraphics[width=\textwidth]{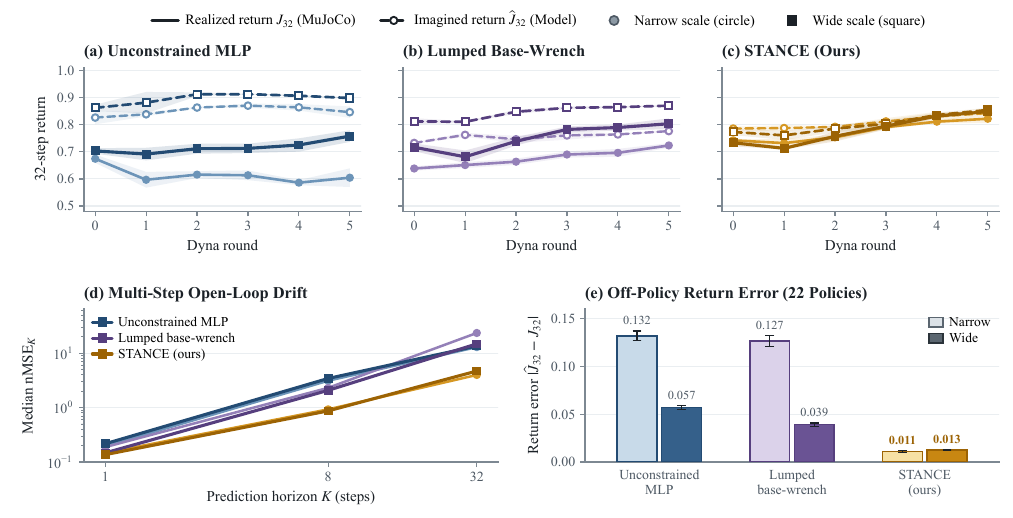}
\caption{\textbf{Standing-balance Dyna optimization, open-loop drift, and off-policy return calibration.} (a--c) Realized MuJoCo vs.\ imagined 32-step returns across Dyna rounds $0\text{--}5$ (mean $\pm$ SD, three seeds, 64 starts/round) for narrow and wide (a) unconstrained MLPs, (b) lumped base-wrench residuals, and (c) STANCE. (d) Multi-step open-loop error $\operatorname{nMSE}_K$ (median over 1350 windows, three seeds). (e) Off-policy return prediction error $|\widehat{J}_{32} - J_{32}|$ averaged across 22 fixed balance policies (mean $\pm$ SD across three world-model seeds).}
\label{fig:learning}
\end{figure*}

\begin{remark}[Directional cone and soft-gate scope]
\label{prop:set}
Unlike an isotropic norm cap, Equation~\ref{eq:cone_map} separates upward normal support from horizontal shear bounded by $\mu f_{n,i}$. Since $S_b B = 0$, the output layer places $S_b\tau_\theta \in \mathcal{W}_b(s, \mu)$ by construction, where Appendix~\ref{app:proof} shows $\mathcal{W}_b(s, \mu)$ is compact, convex, and monotone in $\mu$, contracting shear below training frictions. Because $f_{\max}$ is a high numerical cap, soft gating leaves $g_i f_{\max} \approx 140\text{ N}$ per site at $\bar{h}_i = 2\text{ cm}$ and does not algebraically exclude hover; non-levitation and support-hull fidelity emerge from rollout fitting in Table~\ref{tab:app_wrench}a.
\end{remark}

\paragraph{Parameter selection across robots.}
Candidate sites $P$ come automatically from the robot's collision geometry ($P{=}64$ on the $35\text{ kg}$ G1, $P{=}23$ on the $15\text{ kg}$ Go2), while joint residual bounds $\tau_{\mathrm{scale}}$ come from random-exploration statistics in Appendix~\ref{app:proof}. Force scale $f_s = 100\text{ N}$ ($\approx 0.3\,mg$ on G1, $0.25\text{--}0.7\,mg$ across robots) matches stance limb load, while cap $f_{\max} = 3000\text{ N}$ ($\approx 9\,mg$) sits above $3\text{--}5\,mg$ impact peaks so $\tanh$ stays linear in normal contact, allowing Go2 to reuse G1's force and gate constants unchanged ($d_0 = w = 5\text{ mm}$, holding down to $w = 1\text{ mm}$ in Table~\ref{tab:app_wrench}c).

\subsection{Substep Integration and Differentiable Dyna Loop}
Each $20\text{ ms}$ control step at $50\text{ Hz}$ holds $\tau_\theta$ constant across $N_{\mathrm{sub}}$ semi-implicit Euler substeps with implicit joint damping, using $N_{\mathrm{sub}}{=}4$ in model fitting and $N_{\mathrm{sub}}{=}2$ in policy BPTT, via root-origin spatial algebra and sparse tree $L^\top L$ solves \citep{featherstone2005,featherstone2008rbda} detailed in Algorithm~\ref{alg:stance} and Appendices~\ref{app:proof}--\ref{app:compute}. With manifold state difference $\ominus$ and empirical state-scale diagonal $D$, world models minimize $K{=}8$-step normalized error $\operatorname{nMSE}_K$, $\mathcal{L}_{\mathrm{WM}}(\theta) = \frac{1}{K d_s}\sum_{k=1}^K \allowbreak\norm{D^{-1}(\widehat{s}_{t+k}\ominus s_{t+k})}_2^2$. Dyna alternates $H{=}32$-step discounted policy BPTT at $\gamma{=}0.98$ with terminal critic $V_\psi(\widehat{s}_H)$, $2\text{ s}$ environment rollouts, and replay world-model refitting.
\section{Decomposing Contact Routing and Scaling}
\label{sec:experiments}
\subsection{Experimental Setup and Evaluation Protocol}
\label{sec:protocol}
We evaluate world models across MuJoCo \citep{todorov2012mujoco} and Drake's compliant-contact solver \citep{castro2022sap} on a 29-joint Unitree G1 humanoid and a 12-joint Unitree Go2 quadruped boundary control (\S\ref{sec:scale}). Three G1 tasks isolate distinct questions: disturbed standing balance tests floating-base stabilization, three-clip walking tests capacity, ensembles, and native Drake learning, and 40-clip LAFAN1 tracking \citep{harvey2020lafan} tests scaling in Dyna and SuperMimic \citep{liao2026supermimic}. We report realized 32-step return, optimism $G_{32}$, and strict 5-second survival to separate stabilization from short-horizon score inflation (Appendix~\ref{app:protocol}, Table~\ref{tab:protocol}). Models span \emph{narrow}, \emph{medium}, and \emph{wide} trunk tiers, and \S\S\ref{sec:scale}--\ref{sec:boundaries} pit narrow STANCE against a wide MLP to rule out capacity advantages.

\begin{table}[!t]
\caption{\textbf{Factorizing site routing, constraints, projection, and analytical contact.} Three-seed means (200 shared starts/seed, $10^5$ random pretraining steps) on G1 standing balance ($\mu{\in}[0.3,1.2]$, $1\text{ Hz}$ pushes, $\sigma{=}0.5\text{ m/s}$) and 3-clip walking ($\sigma{=}0.2\text{ m/s}$, pushed / unpushed; full diagnostics in Tables~\ref{tab:app_wrench}--\ref{tab:app_grad}).}
\label{tab:ablation}
\begin{small}
\centering\setlength{\tabcolsep}{0pt}\setlength{\aboverulesep}{0pt}\setlength{\belowrulesep}{0pt}\renewcommand{\arraystretch}{1.02}
\begin{tabular*}{\columnwidth}{@{\extracolsep{\fill}}lrrr@{}}\toprule
 & \multicolumn{2}{c}{Standing balance} & 3-clip walk\\\cmidrule(lr){2-3}\cmidrule(l){4-4}
Contact formulation & $G_{32}$ & 5 s (\%) & 5 s (\%)\\\midrule
Full STANCE & $\mathbf{+0.009}$ & $67.7 \pm 9.0$ & $33.7$/$\mathbf{52.7}$\\
No clearance gate & $+0.023$ & $56.3 \pm 11.9$ & $19.7$/$38.5$\\
No unilaterality & $+0.021$ & $54.5 \pm 15.9$ & $\mathbf{35.8}$/$52.2$\\
No friction cone & $+0.016$ & $\mathbf{76.8 \pm 2.3}$ & $27.7$/$40.3$\\\midrule
Unconstrained sites & $+0.019$ & $60.7 \pm 15.4$ & $27.3$/$40.5$\\
Lumped base-wrench & $+0.063$ & $9.0 \pm 6.9$ & $4.5$/$8.3$\\
Projected lumped & $+0.115$ & $0.2 \pm 0.3$ & $2.2$/$4.0$\\
Analytic contact & $+0.023$ & $0.3 \pm 0.6$ & $0.2$/$2.3$\\\bottomrule
\end{tabular*}
\end{small}
\end{table}\begin{table*}[!t]
\caption{\textbf{Architecture, capacity, and world-model ensembles on three-clip pushed tracking ($3.2\times 10^5$ steps, $\sigma{=}0.2\text{ m/s}$).} Three-seed means $\pm$ SD on 200 shared starts/seed ($<0.60\text{ m}$ drift 5 s survival; $6000$ pretrain updates, $2000$ for narrow, and $1500$ refit/round; ensembles subtract $\lambda u_t$; narrow regime in Table~\ref{tab:app_small}).}
\label{tab:strong}
\begin{small}
\centering\setlength{\tabcolsep}{6pt}\setlength{\aboverulesep}{0pt}\setlength{\belowrulesep}{0pt}\renewcommand{\arraystretch}{1.04}
\begin{tabularx}{\textwidth}{Xlrrr}\toprule
World-model family & Scale & MuJoCo return & Optimism $G_{32}$ & 5 s survival (\%)\\\midrule
Unconstrained MLP & Wide & $0.800 \pm 0.006$ & $+0.064 \pm 0.007$ & $41.3 \pm 4.9$ \\
5-member MLP ensemble ($\lambda=0.5$) & Wide ($5{\times}$) & $0.848 \pm 0.003$ & $+0.036 \pm 0.002$ & $62.3 \pm 0.8$ \\
5-member MLP ensemble ($\lambda=2$) & Wide ($5{\times}$) & $0.846 \pm 0.001$ & $+0.033 \pm 0.001$ & $63.3 \pm 2.1$ \\
Lumped base-wrench residual & Wide & $0.860 \pm 0.002$ & $+0.022 \pm 0.003$ & $67.2 \pm 6.8$ \\
\midrule
STANCE (ours) & Narrow & $0.867 \pm 0.002$ & $+0.016 \pm 0.001$ & $46.0 \pm 6.1$ \\
STANCE (ours) & Medium & $0.884 \pm 0.001$ & $\mathbf{+0.003 \pm 0.000}$ & $76.3 \pm 2.5$ \\
STANCE (ours) & Wide & $\mathbf{0.886 \pm 0.001}$ & $+0.004 \pm 0.001$ & $\mathbf{78.7 \pm 3.3}$ \\
\bottomrule\end{tabularx}
\end{small}
\end{table*}\begin{table*}[!t]
\caption{\textbf{Controlled world-model swaps on 40 LAFAN1 clips \citep{harvey2020lafan} in Dyna ($11\text{k}$ updates) and SuperMimic \citep{liao2026supermimic} ($16\text{k}$ updates).} Three-run means $\pm$ SD across 1000 starts/run on 32 training and 8 held-out clips (Tables~\ref{tab:app_ppo},~\ref{tab:app_swap}).}
\label{tab:supermimic}
\begin{small}
\centering\setlength{\tabcolsep}{1.9pt}\setlength{\aboverulesep}{0pt}\setlength{\belowrulesep}{0pt}\renewcommand{\arraystretch}{1.04}
\begin{tabularx}{\textwidth}{ll>{\raggedright\arraybackslash}Xrrrr}\toprule
Budget (steps) & RL trainer & World model & Push ret.\ (tr/hd) & Train push 5s & Held-out push 5s & Unpushed 5s (tr/hd)\\\midrule
$1\times$ ($1.2\text{M}$) & Dyna (ours) & Wide MLP & $0.696$/$0.655$ & $53.1 \pm 1.0\%$ & $37.5 \pm 1.8\%$ & $59.5 \pm 1.4\%$/$42.4 \pm 2.4\%$\\
$1\times$ ($1.2\text{M}$) & Dyna (ours) & Wide STANCE & $\mathbf{0.740}$/$\mathbf{0.705}$ & $\mathbf{63.4 \pm 1.1\%}$ & $\mathbf{48.1 \pm 1.7\%}$ & $\mathbf{68.1 \pm 0.9\%}$/$\mathbf{55.5 \pm 1.4\%}$\\\midrule
$4\times$ ($4.8\text{M}$) & Dyna (ours) & Wide MLP & $0.715$/$0.676$ & $59.2 \pm 0.9\%$ & $42.2 \pm 1.0\%$ & $64.6 \pm 1.3\%$/$47.5 \pm 1.5\%$\\
$4\times$ ($4.8\text{M}$) & Dyna (ours) & Wide STANCE & $\mathbf{0.744}$/$\mathbf{0.710}$ & $\mathbf{65.0 \pm 0.9\%}$ & $\mathbf{50.1 \pm 0.2\%}$ & $\mathbf{69.9 \pm 0.4\%}$/$\mathbf{57.4 \pm 0.8\%}$\\\midrule
$137\times$ ($164\text{M}$) & SuperMimic & Wide MLP & $0.784$/$0.758$ & $\mathbf{84.8 \pm 0.4\%}$ & $51.9 \pm 1.0\%$ & $86.5 \pm 0.2\%$/$53.6 \pm 0.8\%$\\
$137\times$ ($164\text{M}$) & SuperMimic & Wide STANCE & $\mathbf{0.788}$/$\mathbf{0.760}$ & $84.7 \pm 0.3\%$ & $\mathbf{52.6 \pm 0.6\%}$ & $\mathbf{87.2 \pm 0.2\%}$/$\mathbf{54.1 \pm 1.3\%}$\\\bottomrule
\end{tabularx}
\end{small}
\end{table*}

\subsection{Site Routing, Smooth Heads, and Constraints}
\label{sec:small}
Local per-site force routing via $J_i(q)^\top$, rather than post-hoc wrench projection or individual clamps, is the primary defense against floating-base exploitation on flat ground (Figure~\ref{fig:learning}, Table~\ref{tab:ablation}). To isolate pelvis mechanics under single-model BPTT (unlike SSRL's history-conditioned ensemble trained with model-free SAC on quadrupeds; \citealp{levy2025ssrl}), our lumped base-wrench ablation shares STANCE's rigid-body integrator yet predicts an unrouted 6D pelvis wrench. Both unconstrained MLPs and lumped base-wrench models decouple pelvis forces from stance limbs, letting BPTT invent virtual base moments that push the center of pressure off the foot and degrade MuJoCo gradient alignment (Appendix~\ref{app:wrench_diag}, Tables~\ref{tab:app_wrench}a,~\ref{tab:app_grad}a). Routing unconstrained site forces via $J_i^\top$ couples pelvis momentum to stance legs, halving validation error and lifting balance and walking survival from $9.0\%$ and $8.3\%$ to $60.7\%$ and $40.5\%$. Conversely, projecting a 6D pelvis wrench onto $\mathcal{W}_b(s,\mu)$ via 24 or 100 ADMM steps stays below $0.7\%$ survival, as minimum-norm splitting across $192$ site forces misallocates leg torques (Table~\ref{tab:app_wrench}b,c).

Individual constraints contribute where a task engages their physical boundary. On dry balance, feet rarely slip so the Coulomb cone stays inactive; dropping the cone avoids boundary kinks and gives $76.8\%$ vs.\ $67.7\%$ survival (within $1.7\text{ SE}$), yet nearly doubles optimism, cuts walking survival by $6\text{--}12$ points on foot-strike shear, and collapses to $3.2\%$ on unseen ice vs.\ $87.2\%$ with the cone (\S\ref{sec:friction}). In walking, clearance gating silences airborne swing feet, so removing gating drops survival $14$ points while removing unilaterality ties within $1\text{ SE}$ under compressive stance loads.

Replacing neural heads with an 86-parameter analytical spring-damper law in the same integrator shows that open-loop fit and median gradient cosine do not guarantee stable global-clipped BPTT (Table~\ref{tab:ablation}, Appendix~\ref{app:grad_audit}). Analytical contact attains lower 8-step error and higher median cosine than STANCE, yet stays at or below $2.3\%$ survival under global norm clipping because steep stick-slip slopes create $10^3\text{--}10^6\times$ grazing-contact spikes (Table~\ref{tab:app_grad}a). Lowering friction to $\mu = 0.1$ with identical parameters softens the slope $7.5\times$, removes spikes, and restores $86.5\%$ survival (Table~\ref{tab:app_grad}b), confirming that $20\text{ ms}$ neural contact heads smooth dry stick-slip transients.\looseness=-1

\subsection{Capacity, Independent Physics Engine, and Speed}
\label{sec:capacity}
Scaling width or adding uncertainty ensembles improves tracking over narrow baselines but still trails matched-scale site routing in low data. On three-clip MuJoCo walking (Table~\ref{tab:strong}), wide STANCE reaches $78.7\%$ pushed survival with $+0.004$ optimism, outperforming a wide MLP ($41.3\%$), five-member wide ensembles ($62.3\text{--}63.3\%$), and a wide lumped residual ($67.2\%$, vs.\ $3.8\%$ narrow in Table~\ref{tab:app_small}). Native Dyna in Drake with zero MuJoCo data confirms solver independence: site routing holds $58.8\text{--}63.0\%$ balance survival where MLPs and lumped residuals stay at or below $13.2\%$, and nearly doubles wide-MLP walking survival from $38.8\%$ to $72.5\%$ (Table~\ref{tab:drake}, Appendix~\ref{app:drake}).\looseness=-1

\begin{table}[!tb]
\caption{\textbf{Native Dyna in Drake \citep{castro2022sap}} with zero MuJoCo data across narrow (top) and wide (bottom) tiers (full metrics including $3{\times}$-updated narrow MLP in Table~\ref{tab:app_drake}b).}
\label{tab:drake}
\begin{small}
\centering\setlength{\tabcolsep}{0pt}\setlength{\aboverulesep}{0pt}\setlength{\belowrulesep}{0pt}\renewcommand{\arraystretch}{1.04}
{\medmuskip=0mu\begin{tabular*}{\columnwidth}{@{\extracolsep{\fill}}lrrrr@{}}\toprule
 & \multicolumn{2}{c}{Standing balance} & \multicolumn{2}{c}{3-clip walking}\\\cmidrule(lr){2-3}\cmidrule(l){4-5}
Family & $G_{32}$ & 5 s (\%) & Ret./gap & 5 s (\%)\\\midrule
STANCE & $\mathbf{+0.014}$ & $62.2 \pm 13.0$ & $0.840$/$+0.033$ & $29.3$/$39.7$\\
Unconstr.\ sites & $+0.016$ & $\mathbf{63.0 \pm 5.7}$ & $0.823$/$+0.049$ & $26.2$/$40.8$\\
Lumped & $+0.039$ & $13.2 \pm 5.0$ & $0.635$/$+0.098$ & $3.8$/$7.7$\\
Analytic & $+0.025$ & $0.0 \pm 0.0$ & $0.161$/$+0.014$ & $0.0$/$0.0$\\\midrule
Wide MLP & $+0.165$ & $1.2 \pm 1.3$ & $0.804$/$+0.068$ & $38.8$/$65.2$\\
Wide STANCE & $\mathbf{+0.014}$ & $58.8 \pm 9.2$ & $\mathbf{0.879}$/$\mathbf{+0.010}$ & $\mathbf{72.5}$/$\mathbf{84.8}$\\\bottomrule
\end{tabular*}}
\end{small}
\end{table}

\begin{figure}[!t]
\centering\includegraphics[width=\columnwidth]{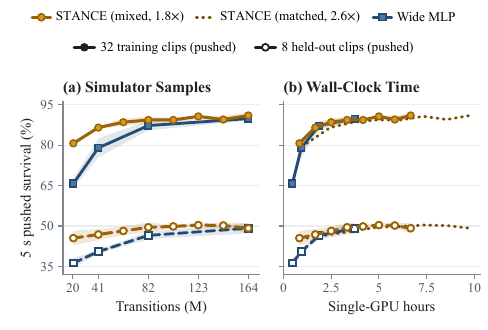}
\caption{\textbf{Full-scale 40-clip convergence by samples and wall-clock time.} Five-second pushed survival in SuperMimic's trainer ($4096$ environments; mean $\pm$ SD on the 200-start milestone subset; 1000-start terminal pool in Table~\ref{tab:supermimic}) vs.\ (a) transitions and (b) projected steady-state GPU hours ($3.7\text{ h}$ MLP vs.\ $6.7/9.8\text{ h}$ mixed/matched STANCE over $40\text{k}$ iterations${=}16\text{k}$ updates).}
\label{fig:tracking}
\end{figure}

\begin{figure*}[!t]
\centering\includegraphics[width=\textwidth]{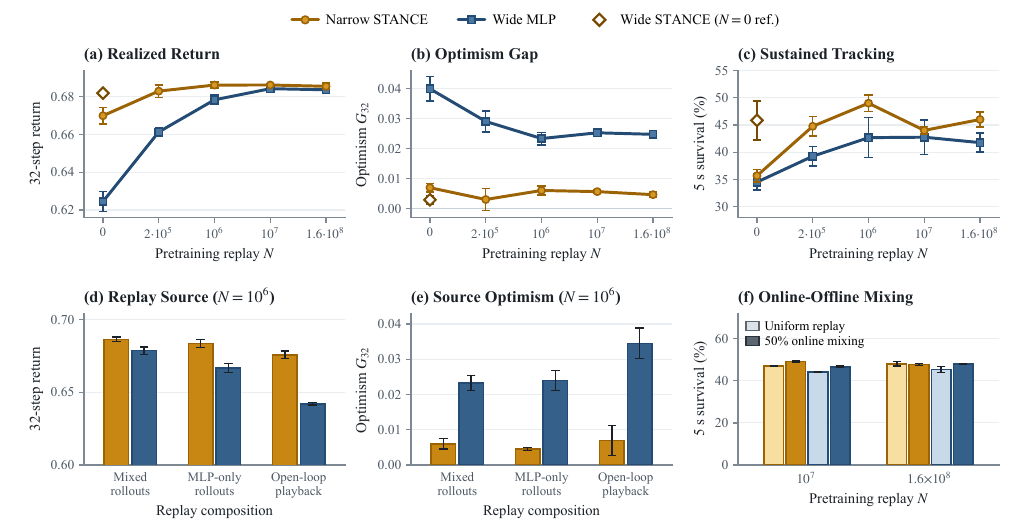}
\caption{\textbf{Closed-loop recovery replay and balanced online sampling narrow nominal gaps.} (a--c) Held-out 40-clip pushed tracking across replay $N$ (mean $\pm$ SD, 200 starts/seed; diamond marks wide STANCE at $N{=}0$, leading both clip sets while narrow capacity caps $N{=}0$ training survival, Table~\ref{tab:app_extended}a). (d,e) Held-out return and optimism at $N{=}10^6$ across mixed closed-loop, MLP-only closed-loop, and open-loop playback. (f) Pooled 1000-start held-out survival at $N{=}10^7$ and $1.6{\times}10^8$ under uniform vs.\ $50\%$ online mixing.}
\label{fig:data}
\end{figure*}

In controlled 40-clip swaps (Table~\ref{tab:supermimic}, Figure~\ref{fig:tracking}), wide STANCE leads the wide MLP in our drift-terminated Dyna loop by $10\text{--}11$ points at $1.2\text{M}$ steps and $6\text{--}8$ points at $4.8\text{M}$ steps. Inside SuperMimic's local-frame trainer (without global $(x,y)$ drift termination), STANCE improves $1.2\text{M}$-step height/tilt survival ($91.4\%$ vs.\ $88.5\%$) and joint error while trailing strict $<0.6\text{ m}$ drift ($42.8\%/17.2\%$ vs.\ $46.9\%/23.7\%$), leads by $7.5\text{--}14.9$ points at $20\text{--}41\text{M}$ steps, and converges to parity at $164\text{M}$ steps (Table~\ref{tab:app_swap}b,c). Although sparse tree $L^\top L$ integration \citep{featherstone2005} costs $1.8\text{--}2.6\times$ more per update (Table~\ref{tab:app_compute}), matching $10\text{k}$-iteration MLP accuracy in $5\text{k}$ iterations halves simulator samples in comparable time.\looseness=-1
\section{Data Coverage vs.\ Contact Routing}
\label{sec:scale}
On a fixed flat surface, dense closed-loop recovery rollouts eventually close the gap between unconstrained networks and contact-routed models by anchoring gradients near disturbed states (Figure~\ref{fig:data}a--c, Table~\ref{tab:app_extended}a). From $N = 0$ to $1.6\times 10^8$ transitions on 40 clips, narrow STANCE cuts optimism $6\text{--}9\times$ at $N = 0$ and leads the wide MLP on held-out clips through $10^6$ steps ($49.0\%$ vs.\ $42.7\%$ pushed survival) before converging to parity at $N \ge 10^7$.

Three replay controls isolate why large pools stabilize unconstrained models (Figure~\ref{fig:data}d--f, Table~\ref{tab:app_extended}b). First, pretraining solely on MLP-collected rollouts at $N = 10^6$ retains comparable return, ruling out reliance on STANCE trajectories. Second, replacing closed-loop recoveries with $10^6$ open-loop playback steps drops MLP return and inflates optimism while leaving STANCE calibrated, showing that \emph{off-nominal recovery states}, not dataset size alone, anchor unconstrained gradients. Third, 50/50 online-offline mixing \citep{ball2023rlpd} prevents $1.6\times 10^8$ offline pools from drowning out new failures, matching survival despite $3\text{--}5\times$ higher MLP optimism. Similarly, on a statically stable 12-joint Unitree Go2 quadruped \citep{song2024quadruped}, four-leg support keeps dry balance and trotting within visited support so all smooth models saturate at $98.5\text{--}100\%$ survival while stiff analytical contact drops to $38\text{--}66\%$ (Table~\ref{tab:app_go2}a).

\begin{figure*}[!t]
\centering\includegraphics[width=\textwidth]{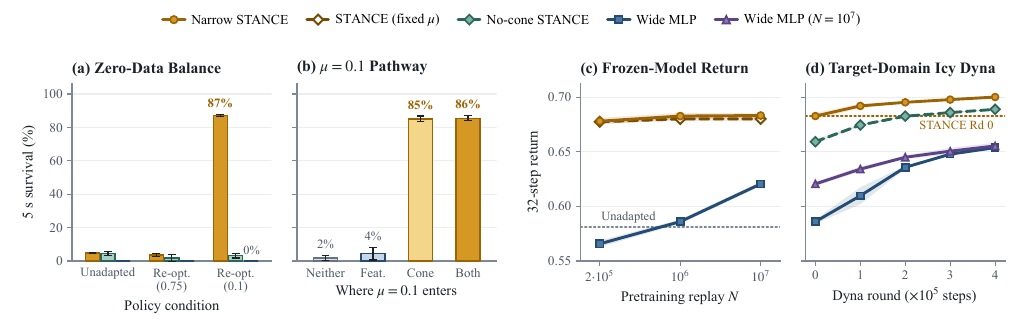}
\caption{\textbf{Zero-data and target-domain icy adaptation ($\mu=0.1$) below training support $[0.3, 1.2]$.} (a) Zero-data G1 balance survival ($\sigma=0.5\text{ m/s}$, 3 seeds) across unadapted and $\mu=0.75$ or $0.1$ re-optimized policies. (b) Balance $2\times 2$ pathway test supplying $\mu=0.1$ to neither path, features only, cone only, or both (Table~\ref{tab:app_extended}c). (c) Frozen-model icy return on 32 training clips across replay $N \in \{2\times 10^5, 10^6, 10^7\}$. (d) Icy Dyna loop ($10^5$ real $\mu=0.1$ steps/round; Table~\ref{tab:friction_grid}).}
\label{fig:friction}
\end{figure*}

\section{Out-of-Support Friction Extrapolation}
\label{sec:friction}
Unlike flat-ground interpolation, extrapolating below training support $\mu \in [0.3, 1.2]$ to unseen ice at $\mu = 0.1$ is not solved by varied-friction replay up to $10^7$ steps or $\mu$-conditioned neural features, requiring an analytical Coulomb cone (Remark~\ref{prop:set}, Figure~\ref{fig:friction}). Every baseline in Figure~\ref{fig:friction} and Table~\ref{tab:friction_grid} trains across $\mu \in [0.3, 1.2]$ and receives the exact same test friction $\mu = 0.1$. Even with $\mu = 0.1$ supplied, re-optimizing G1 balance inside frozen models leaves the $\mu$-conditioned wide MLP at $0.0\%$ survival and no-cone STANCE at $3.2\%$, whereas models with an analytical Coulomb cone reach $87.2\%$ in STANCE ($86.2\%$ zero-shot in Drake, Table~\ref{tab:app_drake}a) and $86.5\%$ in analytical contact (Figure~\ref{fig:friction}a, Table~\ref{tab:app_grad}b).

A $2\times 2$ pathway test inside STANCE confirms the mechanism: supplying $\mu = 0.1$ to Equation~\ref{eq:cone_map}'s cone alone matches updating both paths ($85\%$ vs.\ $86\%$ survival), whereas feeding $\mu = 0.1$ only to the neural encoder collapses to $4\%$ (Figure~\ref{fig:friction}b, Table~\ref{tab:app_extended}c). Icy Go2 trotting at $\mu = 0.12 \notin [0.4, 1.2]$ likewise improves zero-data return only with an analytical cone ($+0.108$, Table~\ref{tab:app_go2}b). On 40-clip agile tracking at $\mu = 0.1$, physical feasibility caps 5 s survival near $17\%$ for both STANCE and no-cone STANCE (vs.\ $0\text{--}6\%$ wide MLP, where per-site routing carries the survival gap), yet the analytical cone improves 32-step return ($0.683$ vs.\ $0.659$) with near-zero optimism ($-0.002$ vs.\ $+0.055$) and surpasses the $10^7$-step MLP after $4\times 10^5$ icy steps (Figure~\ref{fig:friction}c,d, Table~\ref{tab:friction_grid}).

\section{Fine-Tuning Stability and Real G1 Logs}
\label{sec:boundaries}
\begin{figure*}[!t]
\centering\includegraphics[width=\textwidth]{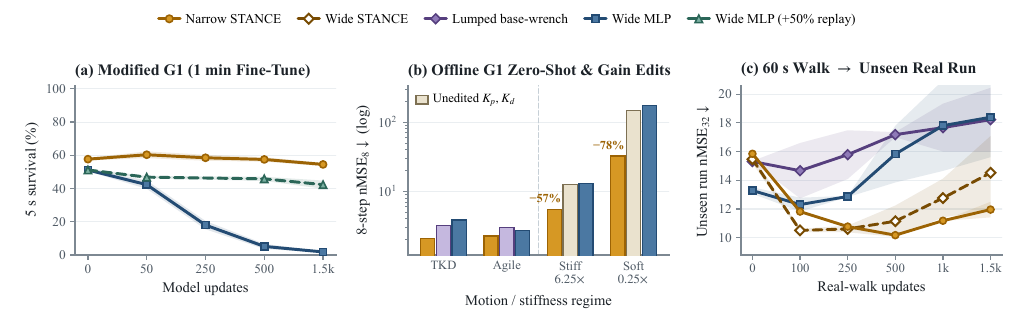}
\caption{\textbf{Small-sample fine-tuning stability and offline evaluation on public Unitree G1 trajectories.} (a) Simulated 40-clip pushed survival across fine-tuning updates on $1\text{ min}$ of data from a modified G1 with eight unobserved physical shifts (3 seeds; Table~\ref{tab:app_shortlog}). (b,c) Offline evaluation on $639\text{ s}$ of public $50\text{ Hz}$ Unitree G1 logs \citep{liao2025beyondmimic} (2 seeds; Appendix~\ref{app:real_hw}): (b) zero-shot $\operatorname{nMSE}_8$ for narrow STANCE across gaits (TKD: Taekwondo) and zero-data $(K_p, K_d)$ gain edits ($6.25\times$ stiff, $0.25\times$ soft; tan: unedited gains; wide STANCE reaches $-82\%$ on soft gains in Table~\ref{tab:app_real_gains}); (c) cross-gait $\operatorname{nMSE}_{32}$ on unseen real running across $60\text{ s}$ real-walking fine-tuning.}
\label{fig:adaptation}
\end{figure*}

\subsection{Small-Sample Fine-Tuning Stability}
\label{sec:calibration}
Fine-tuning $N = 10^6$ pretrained models on only one minute ($3000$ steps) of target-domain trajectories tests whether world models overfit narrow logs and reopen out-of-sample gradient shortcuts. On a modified MuJoCo G1 with eight simultaneous unobserved physical shifts and on a Drake G1 carrying $+5\%$ link payload (Figure~\ref{fig:adaptation}a, Tables~\ref{tab:app_shortlog},~\ref{tab:app_drake}c), unregularized wide-MLP fine-tuning collapses closed-loop BPTT survival from $51.2\%$ to $1.8\%$ in MuJoCo and $1.5\%$ in Drake as held-out dynamics error rebounds. Early stopping at 25 updates or mixing $50\%$ nominal replay mitigates MLP collapse ($42.3\text{--}52.0\%$), whereas STANCE cuts target 8-step error by a third and maintains $54.5\text{--}63.5\%$ closed-loop survival across update budgets without replay mixing.

\subsection{Offline Validation on Public Unitree G1 Logs}
\label{sec:real_logs}
To evaluate sensor-actuator fidelity on physical trajectories without claiming closed-loop hardware deployment, we validate \emph{offline} across $639\text{ s}$ of public $50\text{ Hz}$ Unitree G1 logs \citep{liao2025beyondmimic} spanning walking, running, Taekwondo kicks, agile stunts, and altered PD gains (Figure~\ref{fig:adaptation}b,c, Appendix~\ref{app:real_hw}). In zero-shot rollouts at matched $N = 10^6$ budget, STANCE reduces 8- and 32-step kick errors by $46\%$ and $33\%$ and halves 11-trajectory return-scoring error relative to the wide MLP, while a $1.6\times 10^8$-step wide MLP matches nominal walking and achieves lower 32-step running drift (Table~\ref{tab:app_real_zs}). Editing explicit $(K_p, K_d)$ motor gains zero-data across a $25\times$ stiffness span cuts 8-step error by $78\text{--}82\%$ on soft gains and $56\text{--}57\%$ on stiff gains, a capability shared across explicit-PD grey-box models, whereas low ankle damping raises 8-step oscillation error while reducing 32-step drift (Table~\ref{tab:app_real_gains}). Finally, fine-tuning on $60\text{ s}$ of real walking fits held-out walking tighter in the wide MLP, whereas at $500$ updates only STANCE lowers 32-step error on unseen real running ($15.84$ to $10.18$, while the wide MLP degrades to $15.82$) and attains the lowest unseen kick/stunt error ($28.28$ vs.\ $42.88$; Figure~\ref{fig:adaptation}c, Table~\ref{tab:app_real_adapt}).

\section{Discussion and Limitations}
\label{sec:discussion}
Viewing learned world models as first-order optimization environments clarifies when physical structure is required and when data coverage suffices. Unconstrained predictors succeed when $10^8$ closed-loop transitions densely cover recovery states on a single flat surface \citep{liao2026supermimic} or when four-leg stability keeps a quadruped in support, yet remain vulnerable to floating-base exploitation in low-data bipedal control, unseen low friction, and unregularized one-minute fine-tuning. Pairing per-site Jacobian routing $J_i^\top$ with smooth $20\text{ ms}$ heads under clearance gates and Coulomb cones curbs floating-base shortcuts without privileged force labels and transfers zero-shot to trajectory guidance (Appendix~\ref{app:guidance}).

\paragraph{Morphologies and self-collision.}
Because kinematics, link inertias, and contact sites come directly from a robot's physical model and force scales follow body weight, STANCE transfers across humanoid and quadruped robots without retuning contact hyperparameters. Moreover, because internal self-collisions cancel out in whole-body momentum (Equation~\ref{eq:momentum}), actuated-joint residuals absorb minor limb-to-limb contact without introducing unphysical base forces, leaving explicit self-contact modeling only for deliberate limb-on-limb support.\looseness=-1

\paragraph{Limitations.}
First, our flat-ground model measures clearance against $z = 0$ and supplies known friction $\mu$ in zero-data icy updates; extending smooth gates to stair edges without spatial gradient jumps and identifying $\mu$ online from brief slip trajectories are natural next steps. Second, while sparse tree $L^\top L$ solves run at $1.8\text{--}2.6\times$ SuperMimic's MLP per update and match wall-clock time to target accuracy, fused GPU kinematics kernels could close the per-step gap. Third, all real-robot tests are offline on public G1 logs; closed-loop hardware deployment with state estimation and delay compensation remains essential future work.
\bibliography{references}
\bibliographystyle{abbrvnat}
\clearpage
\appendix
\onecolumn
\raggedbottom
\renewcommand{\topfraction}{0.95}
\renewcommand{\bottomfraction}{0.95}
\renewcommand{\textfraction}{0.04}
\renewcommand{\floatpagefraction}{0.88}
\makeatletter
\setlength{\@fptop}{0pt}
\setlength{\@fpsep}{8pt}
\setlength{\@fpbot}{0pt plus 1fil}
\makeatother
\section{Analytical Properties, Substep Integration, and Computational Efficiency}
\label{app:proof}
\subsection{Verification of Floating-Base Cone Membership}
At any state $s = (q, v)$ and friction $\mu \ge 0$, Equation~\ref{eq:cone_map} confines each site force to the truncated second-order cone $\mathcal{C}_i(s, \mu) = \{(\tilde{\mathbf{f}}_t, \tilde{f}_n) \in \R^2 \times \R : 0 \le \tilde{f}_n \le g_i(s)f_{\max},\; \norm{\tilde{\mathbf{f}}_t}_2 \le \mu \tilde{f}_n\}$. Left-multiplying Equation~\ref{eq:structure} by $S_b = [I_6,\, 0_{6\times n}]$ eliminates the internal joint residual via $S_b B = 0_{6\times n}$, yielding
\[
S_b \tau_\theta(s, a; \xi) = \sum_{i=1}^{P} S_b J_i(q)^\top R_z(\psi)\bigl[\mathbf{f}_{t,i}^\top,\, f_{n,i}\bigr]^\top \in \mathcal{W}_b(s, \mu).
\]
Because each $\mathcal{C}_i(s, \mu)$ is compact, convex, and nested in $\mu$ with $\mathcal{C}_i(s, \mu') \subseteq \mathcal{C}_i(s, \mu)$ for $0 \le \mu' \le \mu$, and linear maps plus finite Minkowski sums preserve all three properties, $\mathcal{W}_b(s, \mu)$ is compact, convex, and monotone in $\mu$.

\subsection{Internal Joint Residual and Multi-Substep Integration}
A zero-initialized linear head maps global trunk features $\mathbf{e}_t$ to $u_{\mathrm{int}} \in \R^n$ with smooth $\pm 10\,\tau_{\mathrm{scale}}$ saturation,
\begin{equation}
\tau_{\theta,\mathrm{int}} = 10\,\tau_{\mathrm{scale}} \odot \tanh(u_{\mathrm{int}} / 10),
\label{eq:int_torque}
\end{equation}
where $\tau_{\mathrm{scale}} \in \R_+^{n}$ is the empirical standard deviation of unmodeled joint generalized forces $B^\top M(q_t)(v_{t+1} - v_{t+1}^{\mathrm{analytic}})/\Delta t$ on random exploration transitions. As in Algorithm~\ref{alg:stance}, each $\Delta t = 20\text{ ms}$ step at $50\text{ Hz}$ evaluates $\tau_\theta(s_t, a_t; \xi)$ once and integrates Equation~\ref{eq:dyn} across $N_{\mathrm{sub}}$ substeps of size $\delta t = \Delta t / N_{\mathrm{sub}}$, using $N_{\mathrm{sub}} = 4$ in fitting and $2$ in BPTT, with implicit diagonal motor damping $M_{\mathrm{imp}} = M(q;\xi) + \operatorname{diag}(0_6,\, \delta t\, k_d \odot \mathbb{I}_{|\tau_{\mathrm{PD}}| < \tau_{\max}})$ and $\mathrm{SO}(3)$ exponential-map updates.

\begin{algorithm}[!ht]
\caption{STANCE Forward Step and Optimization Interfaces}
\label{alg:stance}
\begin{algorithmic}[1]
\small
\STATE \textbf{Input:} State $s_t = (q_t, v_t)$, PD target $a_t \in \R^n$, context $\xi = (\mu, \Delta\mathbf{c}, \Delta q_0)$, substeps $N_{\mathrm{sub}}$, step $\delta t = \Delta t / N_{\mathrm{sub}}$
\STATE Compute forward kinematics, site clearances $h_i(q_t)$, velocities $\dot{\mathbf{x}}_i$, and planar-invariant trunk features $\mathbf{e}_t$
\STATE Evaluate bounded internal residual $\tau_{\theta,\mathrm{int}}$ (Eq.~\ref{eq:int_torque}) and look-ahead gates $g_i(s_t)$ (Eq.~\ref{eq:gate})
\FOR{site $i = 1, \dots, P$ in parallel}
  \STATE Map point-head output into gated Coulomb cone $(\mathbf{f}_{t,i}, f_{n,i}) \in \mathcal{C}_i(s_t, \mu)$ (Eq.~\ref{eq:cone_map}); rotate $\mathbf{f}_{\theta,i} = R_z(\psi)[\mathbf{f}_{t,i}^\top, f_{n,i}]^\top$
\ENDFOR
\STATE Assemble $\tau_\theta \leftarrow \sum_{i=1}^P J_i(q_t)^\top \mathbf{f}_{\theta,i} + B\tau_{\theta,\mathrm{int}}$ \hfill $\triangleright\; S_b\tau_\theta \in \mathcal{W}_b(s_t,\mu)$
\STATE Initialize $(q, v) \leftarrow (q_t, v_t)$
\FOR{substep $m = 1, \dots, N_{\mathrm{sub}}$}
  \STATE Compute analytical $M(q;\xi)$, $b(q,v;\xi)$, saturated PD torque $\tau_{\mathrm{PD}}(q,v,a_t;\xi)$, and $M_{\mathrm{imp}}$
  \STATE Solve $M_{\mathrm{imp}}\dot{v} = B\tau_{\mathrm{PD}} - b(q,v;\xi) + \tau_\theta$ via sparse tree $L^\top L$; update $v \leftarrow v + \delta t\,\dot{v}$, $q \leftarrow \operatorname{Integrate}(q, \delta t\, v)$
\ENDFOR
\STATE \textbf{Return} $\widehat{s}_{t+1} = (q, v)$ for $H$-step policy BPTT or trajectory consistency guidance (Eq.~\ref{eq:guidance})
\end{algorithmic}
\end{algorithm}

\subsection{Computational Efficiency vs.\ SuperMimic}
\label{app:compute}
A naive implementation of sequential kinematic-tree loops and dense $35\times 35$ Cholesky solves makes each world-model and policy gradient-update cycle $15.6\times$ slower than SuperMimic's kinematics-free MLP world model \citep{liao2026supermimic}. Expressing spatial inertias and bias wrenches as batched root-frame matrix products and solving $M_{\mathrm{imp}}\dot{v} = \mathbf{b}_{\mathrm{rhs}}$ via Featherstone's branch-induced sparse $L^\top L$ factorization \citep{featherstone2005} eliminates this overhead without changing states or gradients. Inside SuperMimic's $4096$-environment trainer on the same single GPU in Table~\ref{tab:app_compute}, STANCE takes $2.61\times$ the per-update time of SuperMimic's Wide MLP at matched precision and $1.78\times$ in mixed precision against SuperMimic's default precision. Projected from steady-state update times over $40\text{k}$ rollout iterations ($16\text{k}$ gradient-update cycles), training totals $16\text{k} \times 0.84\text{ s} = 3.7\text{ h}$ for the default MLP versus $6.7\text{ h}$ in mixed and $9.8\text{ h}$ at matched precision for STANCE; reaching $10\text{k}$-iteration MLP accuracy by $5\text{k}$ iterations in Figure~\ref{fig:tracking} and Table~\ref{tab:app_swap}c, STANCE matches wall-clock convergence time.

\begin{table}[!ht]
\caption{\textbf{Per-update training time inside SuperMimic's official $4096$-environment trainer.} Steady-state single-GPU wall-clock breakdown per gradient-update cycle ($16\text{k}$ updates over $40\text{k}$ iterations, $N_{\mathrm{sub}}{=}2$) comparing Wide MLP and Wide STANCE.}
\label{tab:app_compute}
\begin{small}
\centering\setlength{\tabcolsep}{4.5pt}\setlength{\aboverulesep}{0pt}\setlength{\belowrulesep}{0pt}\renewcommand{\arraystretch}{1.05}
\begin{tabularx}{\textwidth}{lXrrrr}\toprule
World model & Rigid-body solver \& precision & Model fit (s) & Policy BPTT (s) & Total / update (s) & Relative cost\\\midrule
Wide MLP (SuperMimic) & Kinematics-free MLP & $0.35$ & $0.49$ & $0.84$ & $1.00\times$\\\midrule
Wide STANCE & Naive dense Cholesky & $5.92$ & $7.16$ & $13.08$ & $15.57\times$\\
Wide STANCE & Sparse tree $L^\top L$ (matched precision) & $0.93$ & $1.27$ & $2.20$ & $2.61\times$\\
Wide STANCE & Sparse tree $L^\top L$ (mixed precision) & $\mathbf{0.66}$ & $\mathbf{0.85}$ & $\mathbf{1.50}$ & $\mathbf{1.78\times}$\\\bottomrule
\end{tabularx}
\end{small}
\end{table}

\section{Architecture, Training, and Task Protocols}
\label{app:protocol}
\subsection{Architectures and Optimization Objectives}
Unitree G1 states have configuration $q \in \R^{36}$ comprising 3D pelvis position, unit quaternion, and $29$ hinge angles, generalized velocity $v \in \R^{35}$, and $d_s = 70$ heading-aligned tangent residuals $\ominus$ normalized by empirical one-step standard deviations $D = \operatorname{diag}(\sigma_\Delta)$, where $D_v$ indexes the 3D root linear velocity. Narrow STANCE ($0.54\text{M}$) uses a $2\times 512 \to 128$ trunk and a shared $2\times 256$ site MLP across $P=64$ candidate contact sites; medium ($4.96\text{M}$) and wide ($9.16\text{M}$) STANCE widen the trunk to $2\times 2048 \to 128$ and $3\times 2048 \to 128$. Narrow and wide lumped base-wrench residuals ($0.64\text{M}$, $8.86\text{M}$) and unconstrained MLPs ($0.66\text{M}$, $8.93\text{M}$) use $3\times 512$ and $3\times 2048$ trunks, while 5-member ensembles ($3.30\text{M}$, $44.6\text{M}$) propagate the member-mean step and penalize step disagreement $u_t$ by $\lambda_{\mathrm{ens}}$. Matched scale tiers share trunk width: wide models differ by under $3\%$ in parameters solely from output-head dimensions, while narrow STANCE uses fewer parameters than narrow baselines. Pretraining uses Adam learning rate $3\times 10^{-4}$ for narrow STANCE, lumped base-wrench residuals, and MLPs and $10^{-4}$ for medium and wide STANCE, while online Dyna refits use $10^{-4}$.

\begin{table}[!ht]
\centering
\caption{\textbf{Core Dyna training budgets across tasks.} Round 0 optimizes the actor before online collection; the scaled regime (Table~\ref{tab:strong}) uses $3\times$ the small-scale (Table~\ref{tab:app_small}) world-model refit updates per round.}
\label{tab:protocol}
\begin{small}
\renewcommand{\arraystretch}{0.94}
\begin{tabular*}{\textwidth}{@{\extracolsep{\fill}}lrrr@{}}
\toprule
Hyperparameter & Disturbed balance & Three-clip tracking & Forty-clip scaling\\
\midrule
Closed-loop collection / refit rounds & 5 & 10 & 10\\
Actor updates per round & 300 & 600 & 1000\\
Model updates per refit (small-scale / scaled) & 500 / 1500 & 500 / 1500 & 1000 / 3000\\
Collected MuJoCo episodes per round & 200 & 200 & 1000\\
Episode length (control steps at $50\text{ Hz}$) & 100 ($2\text{ s}$) & 100 ($2\text{ s}$) & 100 ($2\text{ s}$)\\
Actor batch size / horizon $H$ & $4096 / 32$ & $4096 / 32$ & $4096 / 32$\\
World-model batch size / rollout loss $K$ & $1024 / 8$ & $1024 / 8$ & $1024 / 8$\\
Pretraining steps (small-scale / scaled) & 2000 / 6000 & 2000 / 6000 & 20000 / 20000\\
\bottomrule
\end{tabular*}\par
\end{small}
\end{table}

Policies use $2\times 256$ MLPs trained at learning rate $5\times 10^{-4}$ with global gradient-norm clip $1.0$, adding $0.1$ elementwise gradient clipping and action noise $\sigma_a = 0.1$ versus $0.05$ in scaled Dyna, paired with a $\mathrm{TD}(\lambda)$ critic using $\lambda=0.95$, $\gamma=0.98$, and learning rate $10^{-3}$ across $H{=}32$-step rollouts in $K{=}8$-step models:
\begin{align}
\mathcal{L}_{\mathrm{WM}}(\theta) &= \frac{1}{K d_s}\sum_{k=1}^{K}\norm{D^{-1}\bigl(\widehat{s}_k \ominus s_k\bigr)}_2^2, \qquad \widehat{s}_k = \widehat{F}_\theta(\widehat{s}_{k-1}, a_{k-1}), \quad \widehat{s}_0 = s_0, \label{eq:wm_loss}\\
a_t &= \operatorname{clip}\!\bigl(\bar{a}_t + 0.5\tanh(\pi_\phi(o_t)),\, q_{\min},\, q_{\max}\bigr), \label{eq:res_policy}\\
\widehat{J}^{\mathrm{train}}(\phi) &= \E\!\left[(1-\gamma)\sum_{t=0}^{H-1}\gamma^t\bigl(r(\widehat{s}_t, a_t) - \lambda_{\mathrm{ens}} u_t\bigr) + \gamma^H\mathbf{1}[\mathrm{alive}_H]V_\psi(\widehat{s}_H)\right], \label{eq:bptt_obj}
\end{align}
where $\bar{a}_t$ is the standing pose $q_{\mathrm{def}}$ on balance or next reference pose $q_{t+1}^{\mathrm{ref}}$ on tracking. Evaluation return and optimism are
\begin{equation}
J_H(\phi; M) = \frac{\sum_{t=0}^{H-1}\gamma^t\,\mathbf{1}[\mathrm{alive}_{1:t}]\,r(s_t, a_t)}{\sum_{t=0}^{H-1}\gamma^t}, \qquad
G_H(\phi) = J_H(\phi; \widehat{F}_\theta) - J_H(\phi; F).
\label{eq:eval_metrics}
\end{equation}

\subsection{Task Rewards, Ablations, and Experimental Protocols}
\label{app:exp_guide}
\paragraph{Disturbed standing balance and contact-constraint ablations (\S\ref{sec:small}, Figure~\ref{fig:learning}, Tables~\ref{tab:ablation}, \ref{tab:app_wrench}).}
\label{app:exp_balance}
Starting near upright stance under $1\text{ Hz}$ horizontal pelvis pushes with $\sigma = 0.5\text{ m/s}$, models pretrain on $10^5$ random-action steps and run five Dyna rounds under survival mask $\mathrm{alive}_t = \mathbf{1}[z > 0.45\text{ m} \wedge R_{zz} > 0.3]$ and reward
{\small\begin{equation}
r_{\mathrm{bal}}(s_t, a_t) = 0.4\max(0, R_{zz}) + 0.3\,e^{-(z-z_0)^2/0.08^2} + 0.15\,e^{-\overline{(q_j-q_{\mathrm{def}})^2}/0.09} + 0.15\,e^{-(\norm{v_{\mathrm{lin}}}_2^2+0.2\norm{\omega}_2^2)} - 2\,\overline{(a_t-a_{t-1})^2}.
\label{eq:r_bal}
\end{equation}}
Relative to full STANCE ($f_{n,i} \in [0, g_i(s)f_{\max}]$, $\norm{\mathbf{f}_{t,i}}_2 \le \mu f_{n,i}$), single-operator ablations relax one constraint:
\begin{equation}
\begin{aligned}
\text{\emph{No clearance gate}:}\quad & g_i(s) \equiv 1 \quad (\text{airborne sites exert } f_{n,i} \in [0, f_{\max}]),\\
\text{\emph{No unilaterality}:}\quad & f_{n,i} \in [-g_i(s)f_{\max},\, g_i(s)f_{\max}], \quad \norm{\mathbf{f}_{t,i}}_2 \le \mu |f_{n,i}| \quad (\text{adhesive pull}),\\
\text{\emph{No friction cone}:}\quad & f_{n,i} \in [0, g_i(s)f_{\max}], \quad \mathbf{f}_{t,i} \in [-g_i(s)f_{\max},\, g_i(s)f_{\max}]^2 \quad (\text{unbounded shear}),\\
\text{\emph{Lumped base-wrench}:}\quad & \tau_\theta = [\mathbf{w}_{\theta,b};\, \tau_{\theta,\mathrm{int}}], \quad \mathbf{w}_{\theta,b} \in \R^6 \quad (\text{unconstrained base wrench},\ \mathcal{W}_b = \R^6).
\end{aligned}
\label{eq:ablations}
\end{equation}
Figure~\ref{fig:learning}e evaluates off-policy return MAE $\frac{1}{22}\sum_{m=1}^{22}|J_{32}(\phi_m; \widehat{F}_\theta) - J_{32}(\phi_m; F)|$ across 22 fixed policies spanning random, intermediate, and converged training stages from all model families.

\paragraph{Multi-skill tracking and SuperMimic swap (\S\ref{sec:capacity}, Figures~\ref{fig:tracking}, \ref{fig:app_ppo}, Tables~\ref{tab:strong}--\ref{tab:supermimic}, \ref{tab:app_small}--\ref{tab:app_ppo}, \ref{tab:app_swap}).}
\label{app:exp_tracking}
Policies observe proprioception plus heading-frame reference poses $\{1, 5, 10\}$ steps ahead and maximize
\begin{equation}
r_{\mathrm{track}}(s_t, s_t^{\mathrm{ref}}, a_t) = 0.35\,e^{-e_j/0.15^2} + 0.20\,e^{-e_p/0.15^2} + 0.15\,e^{-e_o/0.30^2} + 0.15\,e^{-e_v} + 0.15\,e^{-e_{\dot{j}}/25} - 2\,\overline{(a_t - a_{t-1})^2},
\label{eq:r_track}
\end{equation}
with joint, root-position, $\mathrm{SO}(3)$ orientation, root-velocity, and joint-velocity errors $(e_j, e_p, e_o, e_v, e_{\dot{j}})$. Strict survival requires $z > 0.40\text{ m}$, $R_{zz} > 0.3$, $\sqrt{e_p} < 0.60\text{ m}$, and $\sqrt{e_j} < 0.60\text{ rad}$. When comparing against controllers without global $(x,y)$ feedback \citep{cheng2024exbody,liao2025beyondmimic,liao2026supermimic,luo2026sonic}, we also report height-and-tilt survival $|z - z^{\mathrm{ref}}| < 0.25\text{ m} \wedge |R_{zz} - R_{zz}^{\mathrm{ref}}| < 0.8$. For Tables~\ref{tab:supermimic} and~\ref{tab:app_swap}, we swap SuperMimic's acceleration MLP directly for wide STANCE ($9.16\text{M}$) inside SuperMimic's official trainer at $1\times$ ($1.2\times 10^6$ steps) and $137\times$ ($1.64\times 10^8$ steps), leaving its actor, reward, termination, critic, and state sampling unchanged.

\paragraph{Replay scaling and causal controls (\S\ref{sec:scale}, Figure~\ref{fig:data}, Table~\ref{tab:app_extended}a,b).}
\label{app:exp_scale}
On 40 LAFAN1 clips, narrow STANCE and wide MLP pretrain on $N \in \{0, 2{\times}10^5, 10^6, 10^7, 1.6{\times}10^8\}$ closed-loop transitions plus $2{\times}10^5$ initial random and playback steps before 10 Dyna rounds collecting up to $10^6$ online transitions $\mathcal{D}_{1:r}$, totaling $1.2\text{M}$ steps at $N{=}0$. Control~(i) restricts $\mathcal{D}_0(10^6)$ to MLP rollouts, Control~(ii) replaces closed-loop recoveries with open-loop PD playback, and Control~(iii) replaces uniform replay sampling with balanced 50/50 batches \citep{ball2023rlpd}:
\begin{equation}
p_{\mathrm{online}}^{\mathrm{unif}}(r, N) = \frac{|\mathcal{D}_{1:r}|}{N + 2{\times}10^5 + |\mathcal{D}_{1:r}|} \le 0.62\% \ \ (N = 1.6\times 10^8), \qquad
B_{\mathrm{refit}} = B_{\mathrm{pool}}^{(512)}(N) \cup B_{\mathrm{online}}^{(512)}(r).
\label{eq:replay_mix}
\end{equation}

\paragraph{Low-friction pathway test (\S\ref{sec:friction}, Figure~\ref{fig:friction}, Tables~\ref{tab:app_extended}c, \ref{tab:friction_grid}).}
\label{app:exp_friction}
Models trained across $\mu \in [0.3, 1.2]$ receive exact unseen test friction $\mu = 0.1$ at evaluation; decoupling the friction scalar fed to the neural encoder $E_\theta$ from Equation~\ref{eq:cone_map}'s analytical Coulomb cone defines the $2\times 2$ pathway test:
\begin{equation}
\mathbf{e}_t = E_\theta(s_t, a_t, \mu_{\mathrm{feat}}), \qquad
\norm{\mathbf{f}_{t,i}}_2 \le \mu_{\mathrm{cone}}\, f_{n,i}, \qquad
(\mu_{\mathrm{feat}}, \mu_{\mathrm{cone}}) \in \{0.75, 0.1\}^2.
\label{eq:routing_2x2}
\end{equation}

\paragraph{One-minute dynamics-shift adaptation (\S\ref{sec:calibration}, Figure~\ref{fig:adaptation}a, Table~\ref{tab:app_shortlog}).}
\label{app:exp_adapt}
Starting from $N=10^6$ pretrained models, world models fine-tune on $1, 5,$ or $20\text{ min}$ of target trajectories under blind nominal context $\xi_0 = (0.75, \mathbf{0}, \mathbf{0})$ while adapting a global logarithmic inertia scale $\alpha \in \R$ and 33-dimensional physical context offset $\Delta\xi \in \R^{33}$:
\begin{equation}
\widetilde{M}(q; \xi_0 + \Delta\xi) = e^{\alpha}\,M(q; \xi_0 + \Delta\xi), \qquad
\mathcal{L}_{\mathrm{adapt}}(\theta, \alpha, \Delta\xi) = \mathcal{L}_{\mathrm{WM}}(\theta, \alpha, \Delta\xi) + \alpha^2.
\label{eq:calibration}
\end{equation}
The eight simultaneous physical shifts of the mismatched target G1 are summarized below:
\begin{center}
\small\setlength{\tabcolsep}{4.5pt}\renewcommand{\arraystretch}{1.02}
\begin{tabularx}{\textwidth}{Xlll}
\toprule
Physical property & Nominal G1 (training) & Mismatched target G1 (test) & Assumed context $\xi_0$\\
\midrule
Link masses \& body inertias & $1.00\times$ URDF nominal & $1.08\times$ uniform across all links & Unobserved ($1.00\times$ assumed)\\
Torso CoM offset $\Delta\mathbf{c}$ & Randomized in training & $(+2.0,\, 0.0,\, -1.0)\text{ cm}$ fixed shift & $\mathbf{0}\text{ cm}$ placeholder\\
Floor Coulomb friction $\mu$ & $\mu \in [0.30, 1.20]$ & $\mu = 0.60$ & $\mu_0 = 0.75$ placeholder\\
Contact solver \& compliance & Elliptic, time const.\ $0.02\text{ s}$ & Pyramidal solver, softer $0.03\text{ s}$ & Unobserved\\
Joint dry friction loss & $0.10\text{ N}\cdot\text{m}$ & $0.25\text{ N}\cdot\text{m}$ ($2.5\times$) & Unobserved\\
Joint viscous damping & Nominal URDF damping & $+0.50\text{ N}\cdot\text{m}\cdot\text{s/rad}$ on all 29 joints & Unobserved\\
Joint-zero calibration $\Delta q_0$ & $\mathbf{0}\text{ rad}$ & Fixed draw $\mathcal{N}(0, 0.01^2\text{ rad}^2)$ & $\mathbf{0}\text{ rad}$ placeholder\\
Actuator torque limits $\tau_{\max}$ & $1.00\times$ nominal limits & $0.90\times$ nominal limits ($-10\%$) & Unobserved\\
\bottomrule
\end{tabularx}
\end{center}

\subsection{Zero-Shot Motion Diffusion Guidance Details}
\label{app:guidance}\label{app:exp_guidance}
\begin{figure}[!ht]
\centering\includegraphics[width=\textwidth]{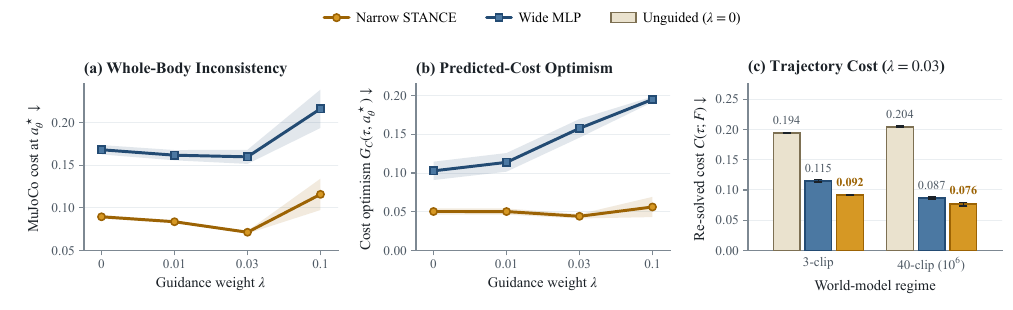}
\caption{\textbf{Zero-shot motion diffusion guidance across weights and world-model regimes.} Guiding Kimodo-G1 across five contact prompts (3 seeds, 16 clips/prompt): (a) MuJoCo violation $C_{\mathrm{full}}(\tau, a_\theta^\star; F)$ ($0.089$ vs.\ $0.168$ at $\lambda{=}0$ via $a_\theta^\star$), (b) cost optimism $G_C = C_v(\tau, a_\theta^\star; F) - C_v(\tau, a_\theta^\star; \widehat{F}_\theta)$, and (c) re-solved violation $C(\tau; F)$ at $\lambda = 0.03$.}
\label{fig:guidance}
\end{figure}

To test whether contact-routed dynamics gradients also transfer outside RL policy training (\S\ref{sec:discussion}), we guide a frozen kinematic humanoid motion diffusion model \citep{tevet2023mdm,yuan2023physdiff,zhang2024physpt,rempe2026kimodo} zero-shot at inference via Diffusion Posterior Sampling \citep{chung2023dps}. Guiding Kimodo-G1 \citep{rempe2026kimodo} across five contact prompts and $\lambda \in \{0, 0.01, 0.03, 0.1\}$ with $240$ clips per weight in Figure~\ref{fig:guidance} and Algorithm~\ref{alg:guidance} maps $30\text{ Hz}$ denoised poses $\hat{x}_0$ at each DDIM step \citep{song2021ddim} via floor-aligned bridge $\Phi$ into $50\text{ Hz}$ states $\tau = (s_0,\dots,s_T)$. Defining whole-body transition residual $C_{\mathrm{full}}(\tau, a; M)$ and 3D pelvis linear-velocity consistency cost $C_v(\tau, a; M)$,
\begin{equation}
C_v(\tau, a; M) = \frac{1}{3T}\sum_{t=0}^{T-1}\norm{D_v^{-1}\bigl(v_{\mathrm{lin}}(M(s_t, a_t)) - v_{\mathrm{lin}}(s_{t+1})\bigr)}_2^2,
\label{eq:guidance}
\end{equation}
two damped Gauss-Newton steps with $\lambda_{\mathrm{LM}} = 10^{-2}$ and $J_{a,t} = \partial e_t / \partial a_t$ on $e_t(a_t) = D^{-1}(\widehat{F}_\theta(s_t, a_t) \ominus s_{t+1})$ infer 29-joint PD targets $a_\theta^\star$:
\begin{equation}
C_{\mathrm{full}}(\tau, a; M) = \frac{1}{d_s T}\sum_{t=0}^{T-1}\norm{D^{-1}\bigl(M(s_t, a_t) \ominus s_{t+1}\bigr)}_2^2, \qquad
\bigl(J_{a,t}^\top J_{a,t} + \lambda_{\mathrm{LM}}\operatorname{diag}(J_{a,t}^\top J_{a,t})\bigr)\Delta a_t = -J_{a,t}^\top e_t(a_t).
\label{eq:c_full_gn}
\end{equation}
Holding $a_\theta^\star$ fixed via stop-gradient $\operatorname{sg}$, outer DPS pulls back Equation~\ref{eq:guidance}'s 3D pelvis linear-velocity residual $C_v(\tau, a_\theta^\star; \widehat{F}_\theta)$ so base momentum errors are not diluted by the 29 joints, with cost optimism $G_C(\tau, a_\theta^\star) = C_v(\tau, a_\theta^\star; F) - C_v(\tau, a_\theta^\star; \widehat{F}_\theta)$. Across Figure~\ref{fig:guidance}a--c, three Gauss-Newton steps in MuJoCo $F$ from warm-start $q_{t+1}^{\mathrm{ref}}$ define re-solved violation $C(\tau; F) = \min_a C_v(\tau, a; F)$: at $\lambda = 0.03$, narrow STANCE cuts $C(\tau; F)$ by $53\text{--}63\%$ from $0.194$ to $0.092$ vs.\ $0.115$ for wide MLP on 3-clip models and from $0.204$ to $0.076$ vs.\ $0.087$ at $N = 10^6$, keeping $99.6\%$ tracking and $0.365\text{ m/s}$ foot skate. At $\lambda = 0.03$, STANCE also lowers whole-body MuJoCo violation $C_{\mathrm{full}}(\tau, a_\theta^\star; F)$ at $a_\theta^\star$ to $0.071$ ($0.089$ unguided, vs.\ $0.160$ under MLP guidance), whereas MLP guidance at $\lambda = 0.1$ exploits pelvis shortcuts with $G_C = 0.195$ and $C_{\mathrm{full}} = 0.216$.

\begin{algorithm}[!ht]
\caption{Zero-Shot Physics-Guided Motion Diffusion Sampling (Appendix~\ref{app:guidance})}
\label{alg:guidance}
\begin{algorithmic}[1]
\small
\STATE \textbf{Input:} Frozen denoiser $D_\psi$ (Kimodo-G1, $30\text{ Hz}$), pretrained world model $\widehat{F}_\theta$ ($50\text{ Hz}$), prompt $c$, weight $\lambda$, $N{=}100$ steps
\STATE Sample $x_N \sim \mathcal{N}(0, I)$; initialize warm-start commands $a_{\mathrm{prev}} \leftarrow \varnothing$ and initial gradient scale $s_0 \leftarrow \varnothing$
\FOR{$k = N - 1$ \textbf{downto} $0$}
  \STATE Predict clean $30\text{ Hz}$ motion features $\hat{x}_0 \leftarrow D_\psi(x_k, k, c)$
  \IF{$k \ge 1$ \textbf{and} $\lambda > 0$}
    \STATE Map to $50\text{ Hz}$ floor-aligned state trajectory $\tau = (s_0,\dots,s_T) \leftarrow \Phi(\hat{x}_0)$
    \STATE Warm-start $a^{(0)}_t$ from $q_{t+1}^{\mathrm{ref}}$ or $a_{\mathrm{prev}}$; run $2$ damped Gauss-Newton steps on $C_{\mathrm{full}}$ (Eq.~\ref{eq:c_full_gn}) to obtain $a_\theta^\star$
    \STATE Compute pullback (stop-gradient $\operatorname{sg}$) $g_k \leftarrow \nabla_{x_k}\, C_v\!\bigl(\Phi(D_\psi(x_k, k, c)),\, \operatorname{sg}(a_\theta^\star);\, \widehat{F}_\theta\bigr)$ (Eq.~\ref{eq:guidance}); set $s_0 \leftarrow \norm{g_k}_\infty$ if $s_0 = \varnothing$
    \STATE Update $x_k \leftarrow \operatorname{DDIM}(x_k, \hat{x}_0, k) - \lambda\, g_k / \max(s_0, \norm{g_k}_\infty)$ and cache $a_{\mathrm{prev}} \leftarrow a_\theta^\star$
  \ELSE
    \STATE Update $x_k \leftarrow \operatorname{DDIM}(x_k, \hat{x}_0, k)$
  \ENDIF
\ENDFOR
\STATE \textbf{Return} $\tau = \Phi(x_0)$ and commands $a_\theta^\star$ for MuJoCo audit ($C_{\mathrm{full}}, G_C, C(\tau; F)$, foot slip, closed-loop tracking)
\end{algorithmic}
\end{algorithm}

\section{Extended Experimental Tables and Diagnostics}
\label{app:extended}
\begin{figure}[!ht]
\centering\includegraphics[width=\textwidth]{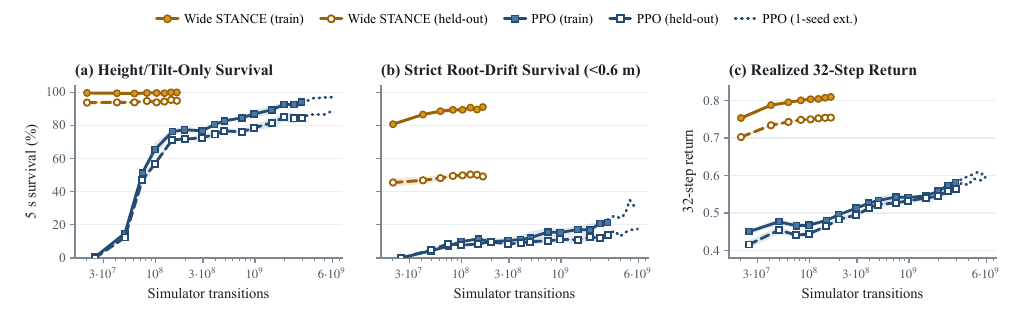}
\caption{\textbf{Sample-efficiency comparison against BeyondMimic-style PPO on 40 pushed clips (\S\ref{sec:capacity}).} Comparing parallel local-frame PPO tracking \citep{schulman2017ppo,peng2018deepmimic,rudin2022leggedgym,liao2025beyondmimic} ($4096$ environments, $24$ steps/iteration; three seeds to $2.95\times 10^9$ steps plus single-seed extension to $5.90\times 10^9$) against Wide STANCE inside SuperMimic's trainer on the 200-start milestone subset ($\sigma=0.2\text{ m/s}$ pushes; 1000-start terminal pool in Table~\ref{tab:supermimic}): (a) height/tilt-only survival (where PPO reaches $97.0\%/89.0\%$), (b) strict $<0.6\text{ m}$ root-drift survival (lower for local-frame PPO, which observes no global $(x,y)$ feedback against $1\text{ Hz}$ pushes), and (c) realized 32-step return.}
\label{fig:app_ppo}
\end{figure}

Tables~\ref{tab:app_small}--\ref{tab:app_swap} and Figure~\ref{fig:app_ppo} report complete numerical results for \S\S\ref{sec:experiments}--\ref{sec:boundaries}, followed by mechanistic diagnostics in \S\S\ref{app:wrench_diag}--\ref{app:go2}.

\begin{table}[!ht]
\caption{\textbf{Small-scale three-clip Dyna regime ($3.2\times 10^5$ transitions; \S\ref{sec:capacity}).} Mean $\pm$ SD across three seeds on 200 shared starts/seed ($500$ refit updates/round, $\sigma_a = 0.05$; compare with Table~\ref{tab:strong}).}
\label{tab:app_small}
\begin{small}
\centering\setlength{\tabcolsep}{4pt}\setlength{\aboverulesep}{0pt}\setlength{\belowrulesep}{0pt}\renewcommand{\arraystretch}{0.99}
\begin{tabularx}{\textwidth}{Xlrrrr}\toprule
World-model family & Scale & Params (M) & MuJoCo return & Optimism $G_{32}$ & 5 s survival (\%)\\\midrule
Unconstrained MLP & Narrow & 0.66 & $0.406 \pm 0.028$ & $+0.239 \pm 0.024$ & $0.0 \pm 0.0$ \\
5-member MLP ensemble ($\lambda=2$) & Narrow & 3.30 & $0.635 \pm 0.007$ & $+0.110 \pm 0.005$ & $4.7 \pm 1.6$ \\
Lumped base-wrench residual & Narrow & 0.64 & $0.664 \pm 0.008$ & $+0.098 \pm 0.003$ & $3.8 \pm 2.5$ \\
STANCE (ours) & Narrow & 0.54 & $\mathbf{0.857 \pm 0.003}$ & $\mathbf{+0.024 \pm 0.001}$ & $\mathbf{32.8 \pm 2.0}$ \\
\bottomrule\end{tabularx}
\end{small}
\end{table}

\begin{table}[!ht]
\caption{\textbf{BeyondMimic-style PPO vs.\ Wide STANCE milestones on 40 pushed clips (\S\ref{sec:capacity}).} Three-seed means at $4096$ parallel environments on the 200-start milestone subset ($5.90\times 10^9$ extends one seed; cf.\ Table~\ref{tab:supermimic}'s 1000-start terminal pool); local-frame PPO observes no global $(x,y)$ position so strict $<0.6\text{ m}$ drift survival lags height/tilt survival under pushes.}
\label{tab:app_ppo}
\begin{small}
\centering\setlength{\tabcolsep}{4pt}\setlength{\aboverulesep}{0pt}\setlength{\belowrulesep}{0pt}\renewcommand{\arraystretch}{0.96}
\begin{tabularx}{\textwidth}{Xlrrrr}\toprule
Method & Transitions & Height/tilt 5s (tr/hd) & Strict 5s (tr/hd) & 32-step ret.\ (tr/hd) & Joint MAE (tr/hd)\\\midrule
Wide STANCE ($5\text{k}$ iters) & $2.05\times 10^7$ & $99.5\%$/$93.7\%$ & $80.7\%$/$45.5\%$ & $0.753$/$0.702$ & $0.085$/$0.099$\\
Wide STANCE ($10\text{k}$ iters) & $4.10\times 10^7$ & $99.3\%$/$93.8\%$ & $86.5\%$/$46.8\%$ & $0.788$/$0.734$ & $0.067$/$0.084$\\
Wide STANCE ($20\text{k}$ iters) & $8.19\times 10^7$ & $99.5\%$/$94.7\%$ & $89.3\%$/$\mathbf{49.5\%}$ & $0.800$/$0.748$ & $0.061$/$0.079$\\
Wide STANCE ($40\text{k}$ iters) & $1.64\times 10^8$ & $\mathbf{99.8\%}$/$\mathbf{94.8\%}$ & $\mathbf{91.0\%}$/$49.2\%$ & $\mathbf{0.810}$/$\mathbf{0.754}$ & $\mathbf{0.059}$/$\mathbf{0.077}$\\\midrule
PPO ($250$ iters) & $2.46\times 10^7$ & $0.5\%$/$0.0\%$ & $0.0\%$/$0.0\%$ & $0.450$/$0.416$ & $0.191$/$0.187$\\
PPO ($500$ iters) & $4.92\times 10^7$ & $14.8\%$/$12.3\%$ & $4.3\%$/$4.8\%$ & $0.477$/$0.454$ & $0.180$/$0.174$\\
PPO ($1000$ iters) & $9.83\times 10^7$ & $65.3\%$/$56.7\%$ & $9.8\%$/$7.7\%$ & $0.467$/$0.444$ & $0.178$/$0.176$\\
PPO ($3000$ iters) & $2.95\times 10^8$ & $76.7\%$/$72.5\%$ & $10.5\%$/$8.3\%$ & $0.513$/$0.495$ & $0.152$/$0.154$\\
PPO ($10\text{k}$ iters) & $9.83\times 10^8$ & $86.8\%$/$78.5\%$ & $15.3\%$/$11.2\%$ & $0.541$/$0.533$ & $0.142$/$0.140$\\
PPO ($30\text{k}$ iters) & $2.95\times 10^9$ & $94.2\%$/$84.3\%$ & $21.5\%$/$13.8\%$ & $0.581$/$0.564$ & $0.126$/$0.128$\\
PPO ($60\text{k}$ iters, 1 seed) & $5.90\times 10^9$ & $97.0\%$/$89.0\%$ & $32.0\%$/$17.5\%$ & $0.614$/$0.596$ & $0.114$/$0.115$\\
\bottomrule\end{tabularx}
\end{small}
\end{table}

\begin{table}[!ht]
\caption{\textbf{Forty-clip replay scaling, online-offline Dyna refitting, and balance friction-pathway ablations (\S\S\ref{sec:scale}--\ref{sec:friction}).} Complementing Figures~\ref{fig:data} and~\ref{fig:friction}b across 32 training and 8 unseen-subject held-out clips (three seeds at $N \in \{0, 10^6\}$ and in \emph{c}; two seeds otherwise).}
\label{tab:app_extended}
\begin{small}
\centering\setlength{\tabcolsep}{5pt}\setlength{\aboverulesep}{0pt}\setlength{\belowrulesep}{0pt}\renewcommand{\arraystretch}{1.04}
\begin{tabularx}{\textwidth}{lXrrrr}\toprule
\multicolumn{6}{l}{\emph{(a) Forty-clip replay scaling across training and held-out splits (Narrow STANCE $0.54\text{M}$ vs.\ Wide MLP $8.93\text{M}$)}}\\
Pretraining replay $N$ & World model & Train ret.\,/\,$G_{32}$ & Train push 5s & Held-out ret.\,/\,$G_{32}$ & Held-out push 5s\\\midrule
$0$ & Wide MLP & $0.712$\,/\,${+}0.027$ & $\mathbf{55.7\%}$ & $0.624$\,/\,${+}0.040$ & $34.5\%$\\
$0$ & Narrow STANCE & $\mathbf{0.742}$\,/\,$\mathbf{{+}0.003}$ & $47.0\%$ & $\mathbf{0.670}$\,/\,$\mathbf{{+}0.007}$ & $\mathbf{35.7\%}$\\
$2\times 10^5$ & Wide MLP & $0.737$\,/\,${+}0.023$ & $60.5\%$ & $0.661$\,/\,${+}0.029$ & $39.2\%$\\
$2\times 10^5$ & Narrow STANCE & $\mathbf{0.757}$\,/\,$\mathbf{{+}0.001}$ & $\mathbf{66.8\%}$ & $\mathbf{0.683}$\,/\,$\mathbf{{+}0.003}$ & $\mathbf{44.8\%}$\\
$10^6$ & Wide MLP & $0.753$\,/\,${+}0.017$ & $63.5\%$ & $0.678$\,/\,${+}0.023$ & $42.7\%$\\
$10^6$ & Narrow STANCE & $\mathbf{0.760}$\,/\,$\mathbf{{+}0.002}$ & $\mathbf{67.2\%}$ & $\mathbf{0.686}$\,/\,$\mathbf{{+}0.006}$ & $\mathbf{49.0\%}$\\
$10^7$ & Wide MLP & $0.758$\,/\,${+}0.017$ & $65.0\%$ & $0.684$\,/\,${+}0.025$ & $42.8\%$\\
$10^7$ & Narrow STANCE & $\mathbf{0.762}$\,/\,$\mathbf{{+}0.002}$ & $\mathbf{68.0\%}$ & $\mathbf{0.686}$\,/\,$\mathbf{{+}0.006}$ & $\mathbf{44.0\%}$\\
$1.6\times 10^8$ & Wide MLP & $0.759$\,/\,${+}0.015$ & $66.8\%$ & $0.684$\,/\,${+}0.025$ & $41.8\%$\\
$1.6\times 10^8$ & Narrow STANCE & $\mathbf{0.760}$\,/\,$\mathbf{{+}0.003}$ & $\mathbf{69.5\%}$ & $\mathbf{0.686}$\,/\,$\mathbf{{+}0.005}$ & $\mathbf{46.0\%}$\\\bottomrule
\end{tabularx}
\vspace{3pt}

{\setlength{\tabcolsep}{2.2pt}
\begin{tabularx}{\textwidth}{Xrrrrr}\toprule
\multicolumn{6}{l}{\emph{(b) Balanced online-offline Dyna refitting at $N=10^7$ and $1.6\times 10^8$ on 40 clips (2 seeds $\times$ 1000 starts; 200-start ret.\ is tr/hd)}}\\
Replay \& refit mode & Train push 5s [$G_{32}$] & Held push 5s [$G_{32}$] & Train unpush 5s & Held unpush 5s & 200-start ret.\\\midrule
Wide MLP, $10^7$ offline & $62.1\%$ [${+}0.017$] & $44.2\%$ [${+}0.025$] & $67.8\%$ & $51.7\%$ & $0.758\,/\,0.685$\\
Wide MLP, $10^7$ +$50\%$ online & $63.4\%$ [${+}0.012$] & $46.6\%$ [${+}0.017$] & $68.7\%$ & $53.2\%$ & $0.757\,/\,0.685$\\
Narrow STANCE, $10^7$ offline & $\mathbf{64.8\%}$ [$\mathbf{{+}0.002}$] & $47.0\%$ [${+}0.006$] & $69.7\%$ & $\mathbf{55.2\%}$ & $\mathbf{0.763}\,/\,0.687$\\
Narrow STANCE, $10^7$ +$50\%$ online & $64.2\%$ [${+}0.003$] & $\mathbf{49.1\%}$ [$\mathbf{{+}0.005}$] & $\mathbf{69.9\%}$ & $\mathbf{55.2\%}$ & $0.761\,/\,\mathbf{0.688}$\\\midrule
Wide MLP, $1.6{\times}10^8$ offline & $63.1\%$ [${+}0.015$] & $45.5\%$ [${+}0.025$] & $67.9\%$ & $51.1\%$ & $0.759\,/\,0.684$\\
Wide MLP, $1.6{\times}10^8$ +$50\%$ online & $\mathbf{65.3\%}$ [${+}0.010$] & $\mathbf{48.1\%}$ [${+}0.016$] & $\mathbf{70.4\%}$ & $54.2\%$ & $0.756\,/\,0.683$\\
Narrow STANCE, $1.6{\times}10^8$ offline & $65.2\%$ [$\mathbf{{+}0.003}$] & $\mathbf{48.1\%}$ [$\mathbf{{+}0.005}$] & $70.0\%$ & $54.8\%$ & $\mathbf{0.760}\,/\,\mathbf{0.686}$\\
Narrow STANCE, $1.6{\times}10^8$ +$50\%$ online & $65.1\%$ [$\mathbf{{+}0.003}$] & $47.8\%$ [$\mathbf{{+}0.005}$] & $69.5\%$ & $\mathbf{56.2\%}$ & $\mathbf{0.760}\,/\,\mathbf{0.686}$\\\bottomrule
\end{tabularx}}
\vspace{3pt}

{\setlength{\tabcolsep}{2.4pt}
\begin{tabularx}{\textwidth}{Xrrrrr}\toprule
\multicolumn{6}{l}{\emph{(c) Balance friction-pathway optimization (300 updates, 3 seeds; real return\,/\,$G_{32}$\,/\,5s survival)}}\\
Condition & Neither ($0.75$) & Features only & Cone only & Both paths & Ret.\ MAE (feat/cone)\\\midrule
$\mu=0.1$, pretrained & $0.676/{+}.149/2\%$ & $0.692/{+}.135/4\%$ & $\mathbf{0.810}/\mathbf{{-}.003}/85\%$ & $0.807/\mathbf{{-}.003}/\mathbf{86\%}$ & $0.102/\mathbf{0.011}$\\
$\mu=0.1$, random init & $0.552/{+}.189/0\%$ & $0.539/{+}.200/0\%$ & $\mathbf{0.753}/{+}.003/60\%$ & $0.749/\mathbf{{+}.002}/\mathbf{67\%}$ & $0.102/\mathbf{0.011}$\\
$\mu=0.2$, pretrained & $0.760/{+}.068/29\%$ & $0.755/{+}.071/40\%$ & $\mathbf{0.804}/\mathbf{{+}.009}/\mathbf{83\%}$ & $0.802/{+}.011/\mathbf{83\%}$ & $0.043/\mathbf{0.010}$\\
$\mu=0.2$, random init & $0.607/{+}.127/0\%$ & $0.623/{+}.114/0\%$ & $\mathbf{0.722}/\mathbf{{+}.012}/24\%$ & $0.721/{+}.016/\mathbf{37\%}$ & $0.043/\mathbf{0.010}$\\\bottomrule
\end{tabularx}}
\end{small}
\end{table}

\begin{table}[!ht]
\caption{\textbf{Forty-clip friction-coverage sweep and target-domain icy Dyna loop (\S\ref{sec:friction}).} Three-seed means on 32 training clips (200 shared starts, $\sigma=0.2\text{ m/s}$; unadapted policy scores $0.759$/$59.0\%$ at $\mu=0.75$ and $0.581$/$1.0\%$ at $\mu=0.1$).}
\label{tab:friction_grid}
\begin{small}
\centering\setlength{\tabcolsep}{1.8pt}\setlength{\aboverulesep}{0pt}\setlength{\belowrulesep}{0pt}\renewcommand{\arraystretch}{1.04}
\begin{tabularx}{\textwidth}{Xllrrrr}\toprule
World model & Train $\mu$ & Replay $N$ & $\mu=0.75$ (ret./5s) & $\mu=0.2$ (ret./5s/$G_{32}$) & $\mu=0.1$ (ret./5s/$G_{32}$) & 4-round icy Dyna\\\midrule
Narrow STANCE & $[0.3, 1.2]$ & $2\times 10^5$ & $0.763$/$68.2\%$ & $0.713$/$43.0\%$/$\mathbf{-0.000}$ & $0.678$/$14.8\%$/$-0.004$ & n/a\\
Narrow STANCE & $[0.3, 1.2]$ & $10^6$ & $0.767$/$68.7\%$ & $\mathbf{0.718}$/$43.7\%$/$+0.001$ & $\mathbf{0.683}$/$17.0\%$/$\mathbf{-0.002}$ & $\mathbf{0.700}$/$24.8\%$/$\mathbf{+0.002}$\\
Narrow STANCE & $[0.3, 1.2]$ & $10^7$ & $0.768$/$69.2\%$ & $\mathbf{0.718}$/$\mathbf{44.2\%}$/$+0.002$ & $\mathbf{0.683}$/$\mathbf{17.3\%}$/$-0.003$ & n/a\\
Narrow STANCE & $0.75$ fixed & $2\times 10^5$ & $0.763$/$69.3\%$ & $0.711$/$42.5\%$/$-0.003$ & $0.677$/$14.3\%$/$-0.007$ & n/a\\
Narrow STANCE & $0.75$ fixed & $10^6$ & $0.767$/$69.0\%$ & $0.715$/$43.3\%$/$+0.001$ & $0.680$/$15.2\%$/$-0.004$ & n/a\\
Narrow STANCE & $0.75$ fixed & $10^7$ & $0.768$/$67.5\%$ & $0.716$/$43.2\%$/$+0.002$ & $0.680$/$15.8\%$/$-0.003$ & n/a\\\midrule
No-cone STANCE & $[0.3, 1.2]$ & $10^6$ & $0.767$/$\mathbf{70.2\%}$ & $0.711$/$42.3\%$/$+0.018$ & $0.659$/$16.8\%$/$+0.055$ & $0.689$/$\mathbf{25.2\%}$/$+0.008$\\\midrule
Wide MLP & $[0.3, 1.2]$ & $2\times 10^5$ & $0.747$/$48.8\%$ & $0.657$/$13.5\%$/$+0.092$ & $0.566$/$0.2\%$/$+0.176$ & n/a\\
Wide MLP & $[0.3, 1.2]$ & $10^6$ & $0.764$/$65.7\%$ & $0.682$/$29.5\%$/$+0.060$ & $0.586$/$2.0\%$/$+0.144$ & $0.654$/$21.7\%$/$+0.025$\\
Wide MLP & $[0.3, 1.2]$ & $10^7$ & $\mathbf{0.769}$/$66.7\%$ & $0.699$/$38.7\%$/$+0.032$ & $0.621$/$6.3\%$/$+0.085$ & $0.655$/$25.0\%$/$+0.037$\\
\bottomrule\end{tabularx}
\end{small}
\end{table}

\begin{table}[!ht]
\caption{\textbf{Modified-robot adaptation, nominal forgetting, and small-sample overfitting diagnosis (\S\ref{sec:calibration}).} Three-seed means on 200 shared starts per clip set ($500$ policy updates per adapted model; $1/3$ learning rate at $1500$ updates scores $9.8\%$ vs.\ $59.2\%$ train push 5s; rightmost column reports median eight-step target vs.\ nominal $\operatorname{nMSE}_8$).}
\label{tab:app_shortlog}
\begin{small}
\centering\setlength{\tabcolsep}{3pt}\setlength{\aboverulesep}{0pt}\setlength{\belowrulesep}{0pt}\renewcommand{\arraystretch}{1.00}
\begin{tabularx}{\textwidth}{lXrrrrr}\toprule
Model & Target data \& fine-tuning & Train push (ret./$G_{32}$/5s) & Held 5s & Train unp. & Held unp. & $\operatorname{nMSE}_8$ (tgt/nom)\\\midrule
Wide MLP & $0\text{ min}$ (nominal model) & $0.739$/${+}0.042$/$51.2\%$ & $30.0\%$ & $60.0\%$ & $36.8\%$ & $0.534$/$0.126$\\
Wide MLP & $1\text{ min}$ only ($50$ updates) & $0.730$/${+}0.031$/$42.3\%$ & $26.3\%$ & $54.7\%$ & $33.7\%$ & $0.233$/$0.366$\\
Wide MLP & $1\text{ min}$ only ($250$ updates) & $0.720$/${+}0.047$/$18.0\%$ & $10.5\%$ & $27.5\%$ & $16.2\%$ & $0.292$/$0.446$\\
Wide MLP & $1\text{ min}$ only ($500$ updates) & $0.713$/${+}0.060$/$5.2\%$ & $4.2\%$ & $12.0\%$ & $7.7\%$ & $0.342$/$0.498$\\
Wide MLP & $1\text{ min}$ only ($1500$ updates) & $0.705$/${+}0.070$/$1.8\%$ & $2.7\%$ & $4.0\%$ & $4.7\%$ & $0.414$/$0.581$\\
Wide MLP & $1\text{ min}$ only (early stop, $25$) & $0.730$/${+}0.025$/$49.7\%$ & $29.2\%$ & $62.0\%$ & $36.2\%$ & $0.228$/$0.340$\\
Wide MLP & $1\text{ min}$ + $50\%$ replay ($1500$) & $0.733$/${+}0.034$/$42.3\%$ & $26.3\%$ & $55.8\%$ & $32.8\%$ & $0.254$/$0.137$\\
Wide MLP & $5\text{ min}$ only ($1500$ updates) & $0.724$/${+}0.040$/$25.7\%$ & $15.7\%$ & $41.5\%$ & $23.5\%$ & $0.225$/$0.409$\\
Wide MLP & $20\text{ min}$ only ($1500$ updates) & $0.729$/${+}0.021$/$55.2\%$ & $29.8\%$ & $63.5\%$ & $37.5\%$ & $0.166$/$0.357$\\\midrule
Narrow STANCE & $0\text{ min}$ (nominal model) & $\mathbf{0.745}$/${+}0.029$/$57.7\%$ & $37.0\%$ & $67.2\%$ & $45.8\%$ & $0.458$/$\mathbf{0.091}$\\
Narrow STANCE & $1\text{ min}$ only ($50$ updates) & $0.742$/${+}0.009$/$60.3\%$ & $38.8\%$ & $68.7\%$ & $46.3\%$ & $0.315$/$0.191$\\
Narrow STANCE & $1\text{ min}$ only ($500$ updates) & $0.740$/${+}0.007$/$57.5\%$ & $35.7\%$ & $65.7\%$ & $43.7\%$ & $0.301$/$0.343$\\
Narrow STANCE & $1\text{ min}$ only ($1500$ updates) & $0.739$/${+}0.006$/$54.5\%$ & $33.3\%$ & $64.3\%$ & $41.2\%$ & $0.316$/$0.412$\\
Narrow STANCE & $1\text{ min}$ only (early stop, $25$) & $0.742$/${+}0.009$/$\mathbf{62.3\%}$ & $37.0\%$ & $69.8\%$ & $46.8\%$ & $0.293$/$0.226$\\
Narrow STANCE & $1\text{ min}$ + $50\%$ replay ($1500$) & $0.742$/${+}0.008$/$61.0\%$ & $38.5\%$ & $67.3\%$ & $\mathbf{47.7\%}$ & $0.291$/$0.106$\\
Narrow STANCE & $5\text{ min}$ only ($1500$ updates) & $0.742$/${+}0.004$/$62.0\%$ & $38.7\%$ & $69.5\%$ & $46.8\%$ & $0.190$/$0.291$\\
Narrow STANCE & $20\text{ min}$ only ($1500$ updates) & $0.744$/$\mathbf{{+}0.002}$/$60.8\%$ & $\mathbf{39.2\%}$ & $\mathbf{70.5\%}$ & $\mathbf{47.7\%}$ & $\mathbf{0.159}$/$0.245$\\
\bottomrule\end{tabularx}
\end{small}
\end{table}

\begin{table}[!ht]
\caption{\textbf{Cross-trainer SuperMimic comparisons, termination-rule diagnostics, and intermediate training milestones (\S\ref{sec:capacity}).} Complementing Table~\ref{tab:supermimic} and Figure~\ref{fig:tracking} across three-clip walking (\emph{a}) and 40-clip LAFAN1 tracking (\emph{b,c}).}
\label{tab:app_swap}
\begin{small}
\centering\setlength{\tabcolsep}{3pt}\setlength{\aboverulesep}{0pt}\setlength{\belowrulesep}{0pt}\renewcommand{\arraystretch}{0.98}
\begin{tabularx}{\textwidth}{llXrrr}\toprule
\multicolumn{6}{l}{\emph{(a) Three-clip walking benchmark across data budgets (200 shared starts per seed, 3 seeds)}}\\
Budget (steps / updates) & RL trainer & World model & Pushed ret.\,/\,$G_{32}$ & Pushed 5 s (\%) & Unpushed 5 s\,/\,drift\\\midrule
$1\times$ ($3.2\times 10^5$\,/\,$6600$) & Dyna loop (ours) & Wide MLP ($8.9\text{M}$) & $0.800$\,/\,$+0.064$ & $41.3 \pm 4.9$ & $58.0\%$\,/\,$0.081\text{ m}$\\
$1\times$ ($3.2\times 10^5$\,/\,$6600$) & Dyna loop (ours) & Wide STANCE ($9.2\text{M}$) & $\mathbf{0.886}$\,/\,$\mathbf{+0.004}$ & $\mathbf{78.7 \pm 3.3}$ & $\mathbf{91.5\%}$\,/\,$\mathbf{0.039\text{ m}}$\\
$1\times$ ($3.2\times 10^5$\,/\,$6600$) & SuperMimic & Wide MLP ($8.9\text{M}$) & $0.774$\,/\,n/a & $17.3 \pm 4.0$ & $33.3\%$\,/\,$0.188\text{ m}$\\
$1\times$ ($3.2\times 10^5$\,/\,$\approx 31$ updates) & SuperMimic & Wide MLP ($8.9\text{M}$) & $0.379$\,/\,n/a & $0.0 \pm 0.0$ & $0.0\%$\,/\,$0.139\text{ m}$\\\midrule
$4\times$ ($1.28\times 10^6$\,/\,$6600$) & Dyna loop (ours) & Wide MLP ($8.9\text{M}$) & $0.843$\,/\,$+0.043$ & $63.2 \pm 1.3$ & $77.2\%$\,/\,$0.061\text{ m}$\\
$4\times$ ($1.28\times 10^6$\,/\,$6600$) & Dyna loop (ours) & Wide STANCE ($9.2\text{M}$) & $\mathbf{0.893}$\,/\,$\mathbf{+0.004}$ & $79.5 \pm 2.3$ & $93.2\%$\,/\,$\mathbf{0.037\text{ m}}$\\
$4\times$ ($1.28\times 10^6$\,/\,$6600$) & SuperMimic & Wide MLP ($8.9\text{M}$) & $0.879$\,/\,n/a & $\mathbf{89.7 \pm 3.8}$ & $\mathbf{96.2\%}$\,/\,$0.117\text{ m}$\\\midrule
$256\times$ ($8.2\times 10^7$\,/\,$8000$) & SuperMimic & Wide MLP ($8.9\text{M}$) & $0.911$\,/\,n/a & $99.7 \pm 0.3$ & $100.0\%$\,/\,$0.055\text{ m}$\\\bottomrule
\end{tabularx}
\vspace{3pt}

{\setlength{\tabcolsep}{1.6pt}
\begin{tabularx}{\textwidth}{llXrrrr}\toprule
\multicolumn{7}{l}{\emph{(b) Forty-clip survival, root drift, and joint MAE (3000 starts/split: train push\,/\,held-out push\,/\,train unpushed\,/\,held-out unpushed)}}\\
Budget & Trainer & Wide WM & Strict 5s (\%) & Height/tilt 5s (\%) & Root err.\ (m) & Joint MAE (rad)\\\midrule
$1\times$ & Dyna & STANCE & $\mathbf{63.4}/\mathbf{48.1}/\mathbf{68.1}/\mathbf{55.5}$ & $66.5/49.5/71.2/57.4$ & $\mathbf{.090}/\mathbf{.116}/\mathbf{.068}/\mathbf{.095}$ & $\mathbf{.074}/\mathbf{.095}/\mathbf{.066}/\mathbf{.087}$\\
$1\times$ & SuperMimic & MLP & $46.9/23.7/53.2/26.4$ & $88.5/\mathbf{86.9}/90.3/\mathbf{87.0}$ & $.207/.221/.191/.208$ & $.089/.108/.087/.106$\\
$1\times$ & SuperMimic & STANCE & $42.8/17.2/51.4/21.3$ & $\mathbf{91.4}/85.9/\mathbf{93.5}/86.5$ & $.211/.228/.185/.217$ & $.079/.101/.076/.100$\\\midrule
$4\times$ & Dyna & MLP & $59.2/42.2/64.6/47.5$ & $61.7/43.8/67.7/48.8$ & $.096/.123/.072/.103$ & $.080/.105/.072/.098$\\
$4\times$ & Dyna & STANCE & $65.0/\mathbf{50.1}/69.9/\mathbf{57.4}$ & $68.0/51.8/72.9/59.0$ & $\mathbf{.090}/\mathbf{.116}/\mathbf{.068}/\mathbf{.096}$ & $.073/.094/\mathbf{.064}/\mathbf{.086}$\\
$4\times$ & SuperMimic & MLP & $\mathbf{77.5}/42.1/\mathbf{82.1}/44.4$ & $\mathbf{97.9}/\mathbf{95.0}/\mathbf{98.6}/\mathbf{95.0}$ & $.159/.207/.136/.195$ & $\mathbf{.072}/\mathbf{.090}/.068/.089$\\\midrule
$137\times$ & SuperMimic & MLP & $\mathbf{84.8}/51.9/86.5/53.6$ & $\mathbf{99.7}/\mathbf{97.4}/99.7/\mathbf{97.2}$ & $.122/.189/.095/.176$ & $.059/\mathbf{.077}/.054/\mathbf{.074}$\\
$137\times$ & SuperMimic & STANCE & $84.7/\mathbf{52.6}/\mathbf{87.2}/\mathbf{54.1}$ & $98.9/95.0/\mathbf{99.9}/95.1$ & $\mathbf{.118}/\mathbf{.188}/\mathbf{.093}/\mathbf{.175}$ & $\mathbf{.058}/\mathbf{.077}/\mathbf{.052}/\mathbf{.074}$\\\bottomrule
\end{tabularx}}
\vspace{3pt}

{\setlength{\tabcolsep}{0pt}
\begin{tabular*}{\textwidth}{@{\extracolsep{\fill}}lrrrrr}\toprule
\multicolumn{6}{@{}l}{\emph{(c) SuperMimic milestones ($1.64{\times}10^8$ steps, 200 starts; 3 STANCE seeds, 2 MLP at 5k--20k, 3 at 40k; train\,/\,held 5s)}}\\
Iter.\ (steps) & Wide MLP (push) & Wide STANCE (push) & Wide MLP (unpush) & Wide STANCE (unpush) & STANCE $-$ MLP\\\midrule
$5\text{k}$ ($2.05\times 10^7$) & $65.8\%/36.2\%$ & $\mathbf{80.7\%}/\mathbf{45.5\%}$ & $75.2\%/40.2\%$ & $\mathbf{82.5\%}/\mathbf{46.3\%}$ & ${+}14.9/{+}9.3/{+}7.3/{+}6.1$\\
$10\text{k}$ ($4.10\times 10^7$) & $79.0\%/40.5\%$ & $\mathbf{86.5\%}/\mathbf{46.8\%}$ & $82.8\%/44.5\%$ & $\mathbf{89.3\%}/\mathbf{50.0\%}$ & ${+}7.5/{+}6.3/{+}6.6/{+}5.5$\\
$20\text{k}$ ($8.19\times 10^7$) & $87.2\%/46.5\%$ & $\mathbf{89.3\%}/\mathbf{49.5\%}$ & $89.0\%/50.0\%$ & $\mathbf{89.7\%}/\mathbf{50.3\%}$ & ${+}2.1/{+}3.0/{+}0.7/{+}0.3$\\
$40\text{k}$ ($1.64\times 10^8$) & $89.8\%/\mathbf{49.2\%}$ & $\mathbf{91.0\%}/\mathbf{49.2\%}$ & $90.3\%/50.5\%$ & $\mathbf{91.0\%}/\mathbf{51.5\%}$ & ${+}1.2/{+}0.0/{+}0.7/{+}1.0$\\\bottomrule
\end{tabular*}}
\end{small}
\end{table}

\subsection{Implied-Wrench Diagnostics and Per-Site Routing vs.\ Post-Hoc Projection}
\label{app:wrench_diag}
On 32-step imagined balance rollouts with $\widehat{\dot{v}}_t = (\widehat{v}_{t+1}-v_t)/\Delta t$, Table~\ref{tab:app_wrench}a audits each model's implied floating-base wrench $\widehat{\mathbf{w}}_{b,t}$ via Coulomb cone violation and horizontal center-of-pressure excursion outside active ground sites satisfying $h_i(q_t) \le 2\text{ cm}$, alongside leg-joint load-path misfit $d_{\mathrm{full}}$ evaluated on residual $\widehat{\boldsymbol{\tau}}_{\mathrm{res},t} = M_{\mathrm{imp}}\widehat{\dot{v}}_t + b - B\tau_{\mathrm{PD}}$ with $S_{\mathrm{leg}}$ selecting the 12 leg joints:
\begin{equation}
\widehat{\mathbf{w}}_{b,t} = S_b\bigl(M(q_t)\widehat{\dot{v}}_t + b(q_t, v_t)\bigr), \qquad
d_{\mathrm{full}}(s_t, \widehat{s}_{t+1}) = \min_{\substack{\tilde{\mathbf{f}}_i \in \mathcal{C}_i(s_t, \mu)\\ |\tilde{\tau}_{\mathrm{int}}| \le 10\tau_{\mathrm{scale}}}} \frac{\norm{S_{\mathrm{leg}}\bigl(\widehat{\boldsymbol{\tau}}_{\mathrm{res},t} - B\tilde{\tau}_{\mathrm{int}} - \sum_{i=1}^P J_i(q_t)^\top \tilde{\mathbf{f}}_i\bigr)}_2}{\norm{S_{\mathrm{leg}}\,b_g(q_t)}_2}.
\label{eq:wrench_diag}
\end{equation}
To test whether post-hoc wrench projection can substitute for per-site routing, \emph{Projected lumped} projects $\mathbf{w}_{\theta,b} \in \R^6$ onto $\mathcal{W}_b(s, \mu)$ via $N_{\mathrm{ADMM}} \in \{24, 100\}$ unrolled ADMM steps with $\rho_{\mathrm{reg}} = 10^{-4}$, reaching residual under $1.5\times 10^{-4}$ at $100$ steps,
\begin{equation}
\{\mathbf{f}_i^\star\}_{i=1}^P = \arg\min_{\tilde{\mathbf{f}}_i \in \mathcal{C}_i(s, \mu)} \frac{1}{2}\norm{\sum_{i=1}^P S_b J_i(q)^\top R_z(\psi)\tilde{\mathbf{f}}_i - \mathbf{w}_{\theta,b}}_2^2 + \frac{\rho_{\mathrm{reg}}}{2}\sum_{i=1}^P \norm{\tilde{\mathbf{f}}_i}_2^2,
\label{eq:admm_proj}
\end{equation}
and applies the result either to the 6D base rows or to all joints via $J_i^\top$ in Table~\ref{tab:app_wrench}b,c. Even at $100$ iterations, validation loss remains stuck near $1.93$ and survival at or below $0.7\%$: although routing projected forces via $J_i^\top$ enforces zero cone violation and $0.23\text{ cm}$ CoP excursion, minimum-norm splitting of six pelvis equations across $192$ site forces misallocates individual leg torques, inflating $\operatorname{nMSE}_{32}$ eightfold to $40.76$, raising 22-policy return MAE to $0.174$, and causing $41\text{--}54$ severe gradient spikes above $10$ up to $1.96\times 10^5$ per balance run.

\begin{table}[!htbp]
\caption{\textbf{Complete fit, scoring, implied-wrench / load-path diagnostics, and factorized constraint ablations (\S\ref{sec:small}).} Three-seed means $\pm$ SD on validation windows and 32-step balance rollouts (\emph{a}; $d_{\mathrm{full}}$ is Eq.~\ref{eq:wrench_diag}'s normalized ratio, $\text{N}\cdot\text{m}$ in parentheses; $8.93\text{M}$ Wide MLP mildly overfits the small $10^5$-step balance validation split relative to $0.66\text{M}$ Narrow MLP while improving 22-policy return MAE; Analytic contact $\mathcal{L}_8{=}0.919, \operatorname{nMSE}_{32}{=}4.83$; Wide lumped $\operatorname{nMSE}_{32}{=}14.85$, 22-pol MAE $0.039$), dual-task ablations (\emph{b}), and balance sensitivity and capacity controls (\emph{c}; 200 starts/seed; Narrow MLP $0.604 \pm 0.034$, $G_{32}{=}{+}0.241$, $0.5 \pm 0.9\%$ on 64 starts).}
\label{tab:app_wrench}
\begin{small}
\centering\setlength{\tabcolsep}{2.1pt}\setlength{\aboverulesep}{0pt}\setlength{\belowrulesep}{0pt}\renewcommand{\arraystretch}{0.96}
\begin{tabularx}{\textwidth}{>{\raggedright\arraybackslash}Xrrrrrrr}\toprule
\multicolumn{8}{l}{\emph{(a) Validation fit, open-loop drift, 22-policy return MAE, implied pelvis wrench, and leg load-path misfit}}\\
Dynamics source & Val $\mathcal{L}_8$ & $\operatorname{nMSE}_{32}$ & 22-pol MAE & Cone $>0.1mg$ & CoP out (cm) & CoP $>2\text{ cm}$ & $d_{\mathrm{full}}$ ($\text{N}\cdot\text{m}$)\\\midrule
MuJoCo simulator (reference) & n/a & n/a & n/a & $0.08\%$ & $0.11 \pm 0.01$ & $1.5 \pm 0.2\%$ & $0.034$ ($0.31$)\\
Narrow STANCE ($0.54\text{M}$) & $\mathbf{0.946}$ & $\mathbf{3.92}$ & $\mathbf{0.011}$ & $0.02\%$ & $\mathbf{0.06 \pm 0.01}$ & $\mathbf{0.8 \pm 0.2\%}$ & $\mathbf{0.067}$ ($\mathbf{0.78}$)\\
Unconstrained sites ($0.54\text{M}$) & $1.085$ & $5.08$ & $0.028$ & $1.71\%$ & $0.42 \pm 0.17$ & $6.7 \pm 2.3\%$ & $0.125$ ($1.44$)\\
Lumped base-wrench ($0.64\text{M}$) & $1.950$ & $24.17$ & $0.127$ & $0.20\%$ & $4.24 \pm 0.45$ & $46.7 \pm 3.0\%$ & $0.401$ ($4.43$)\\
Projected lumped (24, base) & $1.918$ & $22.50$ & $0.128$ & $\mathbf{0.00\%}$ & $0.27 \pm 0.04$ & $3.8 \pm 0.7\%$ & $0.363$ ($3.80$)\\
Projected lumped (24, via $J_i^\top$) & $1.971$ & $40.76$ & $0.174$ & $\mathbf{0.00\%}$ & $0.23 \pm 0.10$ & $3.1 \pm 0.9\%$ & $0.134$ ($1.60$)\\
Wide MLP ($8.93\text{M}$) & $2.535$ & $13.18$ & $0.057$ & $3.25\%$ & $6.33 \pm 0.10$ & $37.3 \pm 1.9\%$ & $0.190$ ($2.24$)\\
Narrow MLP ($0.66\text{M}$) & $2.245$ & $13.01$ & $0.132$ & $7.33\%$ & $11.25 \pm 0.47$ & $55.3 \pm 7.0\%$ & $0.404$ ($4.45$)\\\bottomrule
\end{tabularx}
\vspace{1pt}

{\setlength{\tabcolsep}{0pt}\medmuskip=1mu
\begin{tabular*}{\textwidth}{@{\extracolsep{\fill}}lrrrrr@{}}\toprule
\multicolumn{6}{@{}l}{\emph{(b) Dual-task contact-routing, 24-step ADMM projection, and analytic-contact ablations across standing balance and 3-clip walking}}\\
 & \multicolumn{3}{c}{Standing balance} & \multicolumn{2}{c}{3-clip walking}\\\cmidrule(lr){2-4}\cmidrule(l){5-6}
Contact formulation & Return & $G_{32}$ & 5 s (\%) & Pushed ret.\,/\,$G_{32}$ & 5 s (push / unpush)\\\midrule
Full STANCE ($P{=}64, w{=}5\text{ mm}$) & $0.802 \pm 0.019$ & $\mathbf{{+}0.009 \pm 0.003}$ & $67.7 \pm 9.0$ & $\mathbf{0.860}$/$\mathbf{{+}0.023}$ & $33.7 \pm 1.3\%$/$\mathbf{52.7 \pm 0.3\%}$\\
No clearance gate ($g_i \equiv 1$) & $0.768 \pm 0.015$ & $+0.023 \pm 0.006$ & $56.3 \pm 11.9$ & $0.836$/${+}0.027$ & $19.7 \pm 2.9\%$/$38.5 \pm 4.8\%$\\
No unilaterality (signed $f_{n,i}$) & $\mathbf{0.817 \pm 0.004}$ & $+0.021 \pm 0.010$ & $54.5 \pm 15.9$ & $\mathbf{0.860}$/${+}0.024$ & $\mathbf{35.8 \pm 3.5\%}$/$52.2 \pm 8.0\%$\\
No friction cone (dry; ice $3.2\%$) & $0.813 \pm 0.001$ & $+0.016 \pm 0.005$ & $\mathbf{76.8 \pm 2.3}$ & $0.849$/${+}0.031$ & $27.7 \pm 1.3\%$/$40.3 \pm 3.5\%$\\\midrule
Unconstrained sites ($\sum_i J_i^\top \mathbf{f}_i$) & $0.785 \pm 0.027$ & $+0.019 \pm 0.019$ & $60.7 \pm 15.4$ & $0.849$/${+}0.033$ & $27.3 \pm 0.3\%$/$40.5 \pm 2.0\%$\\
Lumped base-wrench ($\mathcal{W}_b = \R^6$) & $0.683 \pm 0.017$ & $+0.063 \pm 0.026$ & $9.0 \pm 6.9$ & $0.665$/${+}0.097$ & $4.5 \pm 1.7\%$/$8.3 \pm 0.8\%$\\
Proj.\ lumped (24-step ADMM, base) & $0.643 \pm 0.012$ & $+0.115 \pm 0.012$ & $0.2 \pm 0.3$ & $0.624$/${+}0.128$ & $2.2 \pm 1.3\%$/$4.0 \pm 1.8\%$\\
Proj.\ lumped (24-step ADMM, $J_i^\top$) & $0.636 \pm 0.035$ & $+0.112 \pm 0.047$ & $0.0 \pm 0.0$ & $0.557$/${+}0.058$ & $0.0 \pm 0.0\%$/$0.0 \pm 0.0\%$\\
Analytic contact (86 params, 4 substeps) & $0.779 \pm 0.014$ & $+0.023 \pm 0.002$ & $0.3 \pm 0.6$ & $0.728$/${+}0.045$ & $0.2 \pm 0.3\%$/$2.3 \pm 1.6\%$\\\bottomrule
\end{tabular*}}
\vspace{1pt}

{\setlength{\tabcolsep}{0pt}\medmuskip=1mu
\begin{tabular*}{\textwidth}{@{\extracolsep{\fill}}llrrr@{}}\toprule
\multicolumn{5}{@{}l}{\emph{(c) Additional standing-balance sensitivity, 100-step ADMM convergence, and wide-scale controls (wide 3-clip walking in Table~\ref{tab:strong})}}\\
Standing-balance variant & Diagnostic role & Return & $G_{32}$ & 5 s (\%)\\\midrule
Sharper gate ($w{=}1\text{ mm}$) & Gate-width sensitivity & $0.794 \pm 0.007$ & $+0.012 \pm 0.008$ & $73.2 \pm 6.0$\\
Foot/ankle sites only ($P{=}28$) & Foot-only site subset & $0.818 \pm 0.004$ & $+0.011 \pm 0.004$ & $\mathbf{75.7 \pm 4.5}$\\
Proj.\ lumped (100-step ADMM, base) & Exact-projection convergence & $0.663 \pm 0.019$ & $+0.101 \pm 0.020$ & $0.7 \pm 0.3$\\
Proj.\ lumped (100-step ADMM, $J_i^\top$) & Exact projection routed via $J_i^\top$ & $0.660 \pm 0.014$ & $+0.097 \pm 0.012$ & $0.0 \pm 0.0$\\
Analytic contact (86 params, 8 substeps) & Doubled substep resolution & $0.720 \pm 0.059$ & $+0.041 \pm 0.009$ & $2.2 \pm 3.3$\\\midrule
Wide STANCE ($9.16\text{M}$) & Wide scale (walk in Table~\ref{tab:strong}) & $\mathbf{0.821 \pm 0.008}$ & $\mathbf{{+}0.005 \pm 0.006}$ & $67.7 \pm 21.5$\\
Wide lumped ($8.86\text{M}$) & Wide scale (walk in Table~\ref{tab:strong}) & $0.779 \pm 0.011$ & $+0.066 \pm 0.016$ & $33.5 \pm 8.8$\\
Wide MLP ($8.93\text{M}$) & Wide scale (walk in Table~\ref{tab:strong}) & $0.738 \pm 0.019$ & $+0.145 \pm 0.015$ & $3.7 \pm 6.4$\\\bottomrule
\end{tabular*}}
\end{small}
\end{table}

\subsection{Analytic Spring-Damper Contact and Finite-Difference Gradient Audit}
\label{app:grad_audit}
To test whether smooth neural contact heads are needed once rigid-body mechanics and site Jacobians are given, \emph{analytic contact} replaces all neural networks with $86$ physical scalars on G1 and $45$ on Go2: per-group stiffness $k_{n,i}$, damping $c_{n,i}$, height offset $\delta z_i$, softness $\beta$, slip speed $v_{\mathrm{slip}}$, friction scale, and joint damping and armature. Each substep evaluates Kelvin-Voigt normal force $f_{n,i} = \operatorname{softplus}(k_{n,i}\phi_i - c_{n,i}\dot{z}_i \sigma(\beta(\delta z_i - h_i)))$ with penetration $\phi_i = \operatorname{softplus}(\beta(\delta z_i - h_i))/\beta$ and regularized Coulomb shear $\mathbf{f}_{t,i} = -\mu f_{n,i}\mathbf{v}_{t,i} / \sqrt{\norm{\mathbf{v}_{t,i}}_2^2 + v_{\mathrm{slip}}^2}$. Comparing per-state 32-step return gradients $\nabla_{a_0} J_{32}(s_0; \widehat{F}_\theta)$ against both unmasked and survival-masked MuJoCo central finite differences at $\epsilon = 5\times 10^{-4}\text{ rad}$ across all $96$ starts per distribution (with zero post-hoc exclusions) alongside a 1-step MuJoCo ascent test $a_0 \leftarrow a_0 + \eta\,\widehat{g}_0/\norm{\widehat{g}_0}_2$ at $\eta = 0.1\text{ rad}$ in Table~\ref{tab:app_grad}a reveals two complementary failure modes. First, unrouted base models and unconstrained MLPs suffer low per-state gradient cosine on on-policy states ($0.135\text{--}0.200$ vs.\ $0.282\text{--}0.358$ for site-routed models) and up to $28.5\%$ false-ascent steps where taking a step along $\widehat{g}_0$ lowers true MuJoCo return. Second, analytical spring-damper contact achieves high median cosine ($0.602\text{--}0.657$) on smooth trajectories yet steep stick-slip slopes $\mu f_{n,i}/v_{\mathrm{slip}}$ create $10^3\text{--}10^6\times$ grazing-contact norm spikes that corrupt global-norm-clipped batch updates. Even at $N_{\mathrm{sub}}{=}8$, $256$ stiff substep evaluations per rollout retain $39\text{--}252\times$ spikes and near-zero $4$-versus-$8$-substep gradient cosine of $0.003$ versus $0.787$ for STANCE, yielding only $2.2\%$ survival; conversely, lowering $\mu$ to $0.1$ with the \emph{same} fitted parameters softens the slope $7.5\times$, removes all spikes, and restores survival to $86.5\%$ in Table~\ref{tab:app_grad}b.

\begin{table}[!htbp]
\caption{\textbf{Zero-exclusion MuJoCo finite-difference 32-step action-gradient audit and stick-slip friction control (\S\ref{sec:small}).} Three-seed means across all 96 starts/distribution ($\epsilon = 5{\times}10^{-4}\text{ rad}$; \emph{unm/msk} reports median per-state cosine without and with the binary $\mathrm{alive}_t$ mask; \emph{Spike} is $\max_m\norm{\widehat{g}_m}/\operatorname{med}_m\norm{\widehat{g}_m}$; \emph{1-step $\Delta J_{32}^{\mathrm{real}}$ / FA} reports median true-MuJoCo return gain and false-ascent rate at $\eta = 0.1\text{ rad}$).}
\label{tab:app_grad}
\begin{small}
\centering\setlength{\tabcolsep}{0pt}\setlength{\aboverulesep}{0pt}\setlength{\belowrulesep}{0pt}\renewcommand{\arraystretch}{0.96}
\begin{tabular*}{\textwidth}{@{\extracolsep{\fill}}lrrrrrr@{}}\toprule
\multicolumn{7}{@{}l}{\emph{(a) Per-state 32-step return gradient cosine (unmasked / masked), spike ratio, and 1-step MuJoCo ascent across all 96 starts}}\\
World-model family & $\operatorname{nMSE}_{1/8/32}$ & Stand (unm/msk) & Stand spk & Policy (unm/msk) & Policy spk & $\Delta J_{32}^{\mathrm{real}}$ / FA\\\midrule
Wide STANCE ($9.16\text{M}$) & $0.133/0.867/4.70$ & $0.448 / 0.448$ & $9\times$ & $0.358 / 0.358$ & $13\times$ & $+0.0023 / 18.8\%$\\
Narrow STANCE ($0.54\text{M}$) & $0.149/0.939/\mathbf{3.92}$ & $0.437 / 0.437$ & $23\times$ & $0.282 / 0.284$ & $21\times$ & $+0.0026 / 13.9\%$\\
Unconstrained sites ($0.54\text{M}$) & $0.160/1.196/5.08$ & $0.440 / 0.440$ & $12\times$ & $0.280 / 0.293$ & $10\times$ & $+0.0025 / 17.4\%$\\
Analytic contact ($N_{\mathrm{sub}}{=}4$) & $0.075/0.799/4.83$ & $0.620 / 0.618$ & $1.92{\times}10^6\times$ & $0.602 / \mathbf{0.657}$ & $4.13{\times}10^3\times$ & $+0.0044 / \mathbf{2.1\%}$\\
Analytic contact ($N_{\mathrm{sub}}{=}8$) & $\mathbf{0.070}/\mathbf{0.761}/4.33$ & $\mathbf{0.654} / \mathbf{0.653}$ & $252\times$ & $\mathbf{0.615} / 0.624$ & $39\times$ & $\mathbf{+0.0068} / 6.6\%$\\
Lumped base-wrench ($0.64\text{M}$) & $0.191/2.286/24.17$ & $0.276 / 0.285$ & $\mathbf{2\times}$ & $0.174 / 0.202$ & $3\times$ & $+0.0025 / 16.3\%$\\
Projected lumped ($24$, base) & $0.188/2.211/22.50$ & $0.221 / 0.232$ & $4\times$ & $0.135 / 0.172$ & $3\times$ & $+0.0019 / 28.1\%$\\
Wide MLP ($8.93\text{M}$) & $0.214/3.415/13.18$ & $0.303 / 0.303$ & $4\times$ & $0.144 / 0.148$ & $4\times$ & $+0.0013 / 28.5\%$\\
Narrow MLP ($0.66\text{M}$) & $0.198/3.098/13.01$ & $0.255 / 0.257$ & $3\times$ & $0.183 / 0.200$ & $3\times$ & $+0.0023 / 16.3\%$\\\bottomrule
\end{tabular*}
\vspace{3pt}

{\setlength{\tabcolsep}{2.4pt}
\begin{tabularx}{\textwidth}{>{\raggedright\arraybackslash}Xrrrrrr}\toprule
\multicolumn{7}{l}{\emph{(b) Causal stick-slip control with identical fitted Analytic Contact ($N_{\mathrm{sub}}{=}4$) parameters (300 BPTT updates, 3 seeds)}}\\
BPTT friction regime & Actor $\norm{\nabla_\phi}$ med & Actor $\norm{\nabla_\phi}$ p90 & Actor $\norm{\nabla_\phi}$ max & Clip $>1.0$ & Clip $>10$ & 5 s survival (\%)\\\midrule
Nominal dry ($\mu \in [0.3, 1.2]$) & $14.39$ & $959.2$ & $6.05\times 10^4$ & $91.4\%$ & $58.1\%$ & $0.0 \pm 0.0\%$\\
Intermediate ($\mu = 0.20$) & $0.22$ & $0.48$ & $2.91$ & $1.1\%$ & $0.0\%$ & $79.5 \pm 6.5\%$\\
Low friction ($\mu = 0.10$) & $\mathbf{0.17}$ & $\mathbf{0.27}$ & $\mathbf{0.88}$ & $\mathbf{0.0\%}$ & $\mathbf{0.0\%}$ & $\mathbf{86.5 \pm 0.9\%}$\\\bottomrule
\end{tabularx}}
\end{small}
\end{table}

\subsection{Independent Physics Engine Validation in Drake}
\label{app:drake}
To rule out simulator-matching bias with MuJoCo, Table~\ref{tab:app_drake}a--c evaluates zero-shot transfer, native from-scratch Dyna learning, and 1-minute $+5\%$-payload adaptation in \textbf{Drake} \citep{castro2022sap}, using a $1\text{ ms}$ MultibodyPlant with the convex SAP solver and Hunt-Crossley compliant point contacts at stiffness $10^6\text{ N/m}$, dissipation $20\text{ s/m}$, and stiction speed $10^{-3}\text{ m/s}$ wrapped at $50\text{ Hz}$ under identical rewards and termination.

\begin{table}[!htbp]
\caption{\textbf{Cross-engine validation in Drake \citep{castro2022sap} (\S\ref{sec:capacity}, \S\ref{sec:boundaries}).} Zero-shot MuJoCo$\to$Drake transfer (\emph{a}), native Drake Dyna with zero MuJoCo data (\emph{b}, 3 seeds), and 1-minute MuJoCo$\to$Drake+$5\%$ payload adaptation (\emph{c}, 2 seeds; 200 starts/seed).}
\label{tab:app_drake}
\begin{scriptsize}
\centering\setlength{\tabcolsep}{0pt}\setlength{\aboverulesep}{0pt}\setlength{\belowrulesep}{0pt}\renewcommand{\arraystretch}{1.08}
\begin{tabular*}{\textwidth}{@{\extracolsep{\fill}}llrrrrr@{}}\toprule
\multicolumn{7}{@{}l}{\emph{(a) Zero-shot transfer of MuJoCo-trained policies and world models into Drake (200 shared starts/seed)}}\\
World-model family & Task \& friction & Drake ret. & Drake $G_{32}$ & Drake 5s (\%) & MuJoCo 5s (\%) & $\Delta$ 5s\\\midrule
Narrow STANCE ($0.54\text{M}$) & Dry balance ($\mu{\in}[0.3,1.2]$) & $\mathbf{0.803}$ & $\mathbf{+0.009}$ & $\mathbf{60.7 \pm 8.5}$ & $\mathbf{67.7\%}$ & $-7.0$\\
Unconstrained sites ($0.54\text{M}$) & Dry balance ($\mu{\in}[0.3,1.2]$) & $0.785$ & $+0.018$ & $53.0 \pm 14.7$ & $60.7\%$ & $-7.7$\\
Lumped base-wrench ($0.64\text{M}$) & Dry balance ($\mu{\in}[0.3,1.2]$) & $0.692$ & $+0.054$ & $12.7 \pm 13.4$ & $9.0\%$ & $+3.7$\\
Wide MLP ($8.93\text{M}$) & Dry balance ($\mu{\in}[0.3,1.2]$) & $0.739$ & $+0.144$ & $3.8 \pm 6.6$ & $3.7\%$ & $+0.2$\\\midrule
Narrow STANCE ($0.54\text{M}$) & Icy balance ($\mu{=}0.1$, zero-data) & $\mathbf{0.811}$ & $\mathbf{-0.008}$ & $\mathbf{86.2 \pm 1.3}$ & $\mathbf{87.2\%}$ & $-1.0$\\
No-cone STANCE ($0.54\text{M}$) & Icy balance ($\mu{=}0.1$, zero-data) & $0.709$ & $+0.125$ & $9.0 \pm 5.3$ & $3.2\%$ & $+5.8$\\
Wide MLP ($8.93\text{M}$) & Icy balance ($\mu{=}0.1$, zero-data) & $0.627$ & $+0.284$ & $0.0 \pm 0.0$ & $0.0\%$ & $0.0$\\\midrule
Wide STANCE ($9.16\text{M}$) & 40-clip $N{=}10^6$ (train / held) & $\mathbf{0.760}/0.680$ & $\mathbf{+0.002}/\mathbf{+0.010}$ & $\mathbf{66.0}/\mathbf{43.0}$ & $\mathbf{68.8}/\mathbf{49.8\%}$ & $-2.8/{-}6.8$\\
Narrow STANCE ($0.54\text{M}$) & 40-clip $N{=}10^6$ (train / held) & $\mathbf{0.760}/\mathbf{0.681}$ & $+0.003/+0.012$ & $62.7/39.5$ & $66.8/49.2\%$ & $-4.1/{-}9.7$\\
Lumped base-wrench ($0.64\text{M}$) & 40-clip $N{=}10^6$ (train / held) & $0.742/0.660$ & $+0.021/+0.035$ & $57.2/31.8$ & $58.2/40.2\%$ & $-1.0/{-}8.4$\\
Wide MLP ($8.93\text{M}$) & 40-clip $N{=}10^6$ (train / held) & $0.749/0.671$ & $+0.022/+0.032$ & $58.2/38.2$ & $62.5/44.8\%$ & $-4.3/{-}6.6$\\\bottomrule
\end{tabular*}
\vspace{1pt}

{\setlength{\tabcolsep}{0pt}
\begin{tabular*}{\textwidth}{@{\extracolsep{\fill}}lrrrrrr@{}}\toprule
\multicolumn{7}{@{}l}{\emph{(b) Native Drake Dyna (zero MuJoCo data, 3 seeds; wide $6000/1500$ updates; $0.66\text{M}$ MLP $3\times$ updates, val.\ loss $2.44{<}2.89$)}}\\
 & \multicolumn{3}{c}{Standing balance} & \multicolumn{3}{c}{3-clip walking}\\\cmidrule(lr){2-4}\cmidrule(l){5-7}
World-model family & Return & $G_{32}$ & 5 s (\%) & Pushed ret.\,/\,$G_{32}$ & 5 s (push / unp.) & Root / joint MAE\\\midrule
Narrow STANCE ($0.54\text{M}$) & $0.815 \pm 0.006$ & $\mathbf{+0.014}$ & $62.2 \pm 13.0$ & $0.840 \pm 0.002$\,/\,$+0.033$ & $29.3 \pm 1.3$ / $39.7\%$ & $0.095\text{ m}$ / $0.097$\\
Unconstrained sites ($0.54\text{M}$) & $0.796 \pm 0.002$ & $+0.016$ & $\mathbf{63.0 \pm 5.7}$ & $0.823 \pm 0.001$\,/\,$+0.049$ & $26.2 \pm 5.0$ / $40.8\%$ & $0.104\text{ m}$ / $0.101$\\
Lumped base-wrench ($0.64\text{M}$) & $0.703 \pm 0.010$ & $+0.039$ & $13.2 \pm 5.0$ & $0.635 \pm 0.006$\,/\,$+0.098$ & $3.8 \pm 0.3$ / $7.7\%$ & $0.142\text{ m}$ / $0.170$\\
Narrow MLP ($0.66\text{M}$, $3{\times}$) & $0.575 \pm 0.054$ & $+0.234$ & $0.0 \pm 0.0$ & $0.471 \pm 0.028$\,/\,$+0.224$ & $0.0 \pm 0.0$ / $0.0\%$ & $0.166\text{ m}$ / $0.152$\\
Analytic contact ($86$ params) & $0.409 \pm 0.403$ & $+0.025$ & $0.0 \pm 0.0$ & $0.161 \pm 0.038$\,/\,$+0.014$ & $0.0 \pm 0.0$ / $0.0\%$ & $0.201\text{ m}$ / $0.343$\\\midrule
Wide MLP ($8.93\text{M}$) & $0.728 \pm 0.017$ & $+0.165$ & $1.2 \pm 1.3$ & $0.804 \pm 0.007$\,/\,$+0.068$ & $38.8 \pm 4.5$ / $65.2\%$ & $0.125\text{ m}$ / $0.088$\\
Wide STANCE ($9.16\text{M}$) & $\mathbf{0.827 \pm 0.004}$ & $\mathbf{+0.014}$ & $58.8 \pm 9.2$ & $\mathbf{0.879 \pm 0.001}$\,/\,$\mathbf{+0.010}$ & $\mathbf{72.5 \pm 1.5}$ / $\mathbf{84.8\%}$ & $\mathbf{0.076\text{ m}}$ / $\mathbf{0.062}$\\\bottomrule
\end{tabular*}}
\vspace{1pt}

{\setlength{\tabcolsep}{1.7pt}
\begin{tabularx}{\textwidth}{>{\raggedright\arraybackslash}Xrrrrr}\toprule
\multicolumn{6}{l}{\emph{(c) One-minute cross-engine adaptation on Drake+$5\%$ link payload ($N{=}10^6$ init, 500 BPTT updates; train / held pushed 5 s)}}\\
World-model family & $0$ updates (unadapted) & Early stop ($25$ updates) & $1\text{ min}$ only ($500$) & $1\text{ min}$ only ($1500$) & $1\text{ min}$ + $50\%$ replay\\\midrule
Wide STANCE ($9.16\text{M}$) & $60.2\% / \mathbf{36.5\%}$ & $59.2\% / \mathbf{36.5\%}$ & $62.5\% / \mathbf{35.8\%}$ & $58.7\% / \mathbf{34.5\%}$ & $\mathbf{65.8\%} / \mathbf{38.8\%}$\\
Narrow STANCE ($0.54\text{M}$) & $\mathbf{62.3\%} / 34.5\%$ & $\mathbf{61.7\%} / 35.0\%$ & $\mathbf{63.5\%} / 34.2\%$ & $\mathbf{60.0\%} / 33.8\%$ & $62.5\% / 36.5\%$\\
Lumped base-wrench ($0.64\text{M}$) & $51.2\% / 29.8\%$ & $50.0\% / 28.7\%$ & $41.8\% / 25.0\%$ & $37.7\% / 20.5\%$ & $54.8\% / 31.0\%$\\
Wide MLP ($8.93\text{M}$) & $51.2\% / 30.2\%$ & $52.0\% / 29.2\%$ & $6.2\% / 3.2\%$ & $1.5\% / 1.2\%$ & $50.0\% / 30.5\%$\\\bottomrule
\end{tabularx}}
\end{scriptsize}
\end{table}

\subsection{Second Morphology: 12-DoF Unitree Go2 Quadruped}
\label{app:go2}
Table~\ref{tab:app_go2}a,b instantiates the 12-joint Unitree Go2 quadruped with $q \in \R^{19}$, $v \in \R^{18}$, $d_s{=}36$, motor gains $K_p{=}40\text{ N}\cdot\text{m/rad}$ and $K_d{=}1.0\text{ N}\cdot\text{m}\cdot\text{s/rad}$, and $P{=}23$ collision spheres reusing G1's force and gate constants across 5-round pushed standing balance at $\sigma{=}0.8\text{ m/s}$, 8-round $0.60\text{ m/s}$ diagonal trotting at $\sigma{=}0.4\text{ m/s}$, and zero-data icy trotting at $\mu{=}0.12 \notin [0.4, 1.2]$.

\begin{table}[!htbp]
\caption{\textbf{Second morphology evaluation on a 12-DoF Unitree Go2 quadruped (\S\ref{sec:scale}, \S\ref{sec:friction}).} Three-seed means $\pm$ SD (200 starts/seed) across nominal dry balance and trotting (\emph{a}, $\mu \in [0.4, 1.2]$; passive balance $52.5\%$) and zero-data icy trotting (\emph{b}, $\mu{=}0.12$).}
\label{tab:app_go2}
\begin{small}
\centering\setlength{\tabcolsep}{2.4pt}\setlength{\aboverulesep}{0pt}\setlength{\belowrulesep}{0pt}\renewcommand{\arraystretch}{1.02}
\begin{tabularx}{\textwidth}{>{\raggedright\arraybackslash}Xrrrrr}\toprule
\multicolumn{6}{l}{\emph{(a) Nominal dry-ground Go2 balance ($\sigma{=}0.8\text{ m/s}$) and $0.60\text{ m/s}$ trotting ($\sigma{=}0.4\text{ m/s}$), plus imagined balance CoP excursion}}\\
 & \multicolumn{2}{c}{Standing balance} & \multicolumn{2}{c}{Diagonal trotting} & Standing balance\\\cmidrule(lr){2-3}\cmidrule(lr){4-5}\cmidrule(l){6-6}
World-model family & Return\,/\,$G_{32}$ & 5 s (\%) & Pushed ret.\,/\,$G_{32}$ & 5 s (push / unp.) & CoP out (cm)\\\midrule
Narrow STANCE ($0.45\text{M}$) & $0.903$\,/\,$+0.004$ & $98.8 \pm 1.3$ & $0.893$\,/\,$\mathbf{+0.006}$ & $99.5 \pm 0.5$ / $\mathbf{100.0}$ & $0.94$\\
No friction cone ($0.45\text{M}$) & $0.911$\,/\,$+0.005$ & $99.7 \pm 0.6$ & $0.914$\,/\,$+0.007$ & $99.8 \pm 0.3$ / $\mathbf{100.0}$ & $\mathbf{0.73}$\\
Unconstrained sites ($0.45\text{M}$) & $0.906$\,/\,$+0.005$ & $98.8 \pm 2.0$ & $0.907$\,/\,$+0.015$ & $\mathbf{100.0 \pm 0.0}$ / $\mathbf{100.0}$ & $8.51$\\
Lumped base-wrench ($0.56\text{M}$) & $0.908$\,/\,$+0.013$ & $98.5 \pm 1.7$ & $0.909$\,/\,$+0.016$ & $99.3 \pm 1.2$ / $99.3$ & $16.18$\\
Wide MLP ($8.70\text{M}$) & $\mathbf{0.919}$\,/\,$\mathbf{+0.003}$ & $\mathbf{100.0 \pm 0.0}$ & $\mathbf{0.921}$\,/\,$+0.008$ & $99.3 \pm 0.8$ / $99.5$ & $5.31$\\
Narrow MLP ($0.56\text{M}$) & $0.907$\,/\,$+0.010$ & $99.3 \pm 0.8$ & $0.906$\,/\,$+0.019$ & $99.8 \pm 0.3$ / $\mathbf{100.0}$ & $25.02$\\
Analytic contact ($45$ params) & $0.495$\,/\,$+0.020$ & $38.2 \pm 34.3$ & $0.528$\,/\,$+0.014$ & $66.3 \pm 57.4$ / $66.7$ & $46.74$\\\bottomrule
\end{tabularx}
\vspace{1pt}

{\setlength{\tabcolsep}{2.6pt}
\begin{tabularx}{\textwidth}{>{\raggedright\arraybackslash}Xrrrrrr}\toprule
\multicolumn{7}{l}{\emph{(b) Zero-data adaptation to unseen icy Go2 pushed trotting ($\mu{=}0.12 \notin [0.4, 1.2]$, 300 BPTT updates in frozen models, 3 seeds)}}\\
World-model family & Unadapted ret. & Re-opt ($\mu{=}0.8$) & Re-opt ($\mu{=}0.12$) & Return gain $\Delta J_{32}$ & Icy $G_{32}$ & Icy 5s (\%)\\\midrule
Narrow STANCE ($0.45\text{M}$) & $0.722$ & $\mathbf{0.743}$ & $\mathbf{0.830 \pm 0.003}$ & $\mathbf{+0.108 \pm 0.043}$ & $\mathbf{+0.045}$ & $\mathbf{24.8 \pm 2.0}$\\
No friction cone ($0.45\text{M}$) & $\mathbf{0.731}$ & $0.733$ & $0.725 \pm 0.010$ & $-0.006 \pm 0.007$ & $+0.147$ & $20.2 \pm 1.3$\\
Unconstrained sites ($0.45\text{M}$) & $0.693$ & $0.692$ & $0.700 \pm 0.007$ & $+0.007 \pm 0.004$ & $+0.175$ & $19.2 \pm 0.8$\\
Wide MLP ($8.70\text{M}$) & $0.727$ & $0.728$ & $0.723 \pm 0.002$ & $-0.004 \pm 0.004$ & $+0.162$ & $17.7 \pm 3.8$\\\bottomrule
\end{tabularx}}
\end{small}
\end{table}

\section{Offline Evaluation on Public Unitree G1 Trajectories}
\label{app:real_hw}
\subsection{Dataset Preprocessing and Zero-Shot Open-Loop Rollouts}
Table~\ref{tab:app_real_zs}a,b evaluates zero-shot open-loop rollouts on $639.2\text{ s}$ of public $50\text{ Hz}$ Unitree G1 trajectories \citep{liao2025beyondmimic} after aligning stance soles to $z = 0$, where $\pm 5\text{ mm}$ floor shifts alter error by under $2\%$. Sequences span $188.7\text{ s}$ of walking ($1260$ windows), $206.7\text{ s}$ of running ($1548$ windows), $174.4\text{ s}$ of Taekwondo kicks ($333$ windows, $11$ motions), $26.6\text{ s}$ of stunts ($108$ windows), and $42.8\text{ s}$ of altered gains in Section~\ref{app:real_gains}. On kicks, STANCE's summed vertical reaction tracks $m(\ddot{z}_{\mathrm{CoM}} + g)$ twice as closely as the lumped base-wrench residual at $r = 0.48\text{--}0.53$ vs.\ $0.25\text{--}0.29$.

\begin{table}[!htbp]
\caption{\textbf{Zero-shot open-loop evaluation on public 50 Hz Unitree G1 trajectories (\S\ref{sec:real_logs}).} Two-seed window-median $\operatorname{nMSE}_8 / \operatorname{nMSE}_{32}$ across four motion categories (\emph{a}) and 11-trajectory Taekwondo 32-step return scoring (\emph{b}).}
\label{tab:app_real_zs}
\begin{small}
\centering\setlength{\tabcolsep}{4.0pt}\setlength{\aboverulesep}{0pt}\setlength{\belowrulesep}{0pt}\renewcommand{\arraystretch}{0.94}
\begin{tabularx}{\textwidth}{Xlrrrr}\toprule
\multicolumn{6}{l}{\emph{(a) Zero-shot open-loop $\operatorname{nMSE}_8 / \operatorname{nMSE}_{32}$ across nominal-gain motion categories}}\\
Simulation-trained model & Pretraining budget & Walking & Running & Taekwondo kicks & Agile stunts\\\midrule
Wide STANCE ($9.16\text{M}$) & $N = 10^6$ + Dyna & $\mathbf{0.293} / \mathbf{4.11}$ & $1.379 / 17.63$ & $\mathbf{2.077} / \mathbf{34.05}$ & $2.437 / 31.80$\\
Narrow STANCE ($0.54\text{M}$) & $N = 10^6$ + Dyna & $0.306 / 4.26$ & $\mathbf{1.355} / 17.52$ & $2.078 / 38.17$ & $\mathbf{2.272} / 32.60$\\
Lumped base-wrench ($0.64\text{M}$) & $N = 10^6$ + Dyna & $0.352 / 4.30$ & $2.989 / 16.76$ & $3.235 / 42.35$ & $2.998 / \mathbf{27.52}$\\
Wide MLP ($8.93\text{M}$) & $N = 10^6$ + Dyna & $0.324 / 4.56$ & $1.478 / \mathbf{15.29}$ & $3.839 / 50.92$ & $2.737 / 33.90$\\
Analytical rigid-body only & Nominal URDF & $7.980 / 418.0$ & $20.13 / 458.0$ & $14.14 / 446.4$ & $15.80 / 439.2$\\\midrule
Narrow STANCE ($0.54\text{M}$) & $N = 0$ (1 seed) & $0.321 / \mathbf{4.19}$ & $1.492 / 18.04$ & $\mathbf{2.208} / \mathbf{29.92}$ & $\mathbf{2.415} / \mathbf{31.40}$\\
Wide MLP ($8.93\text{M}$) & $N = 1.6\times 10^8$ & $\mathbf{0.288} / 4.22$ & $\mathbf{1.362} / \mathbf{15.01}$ & $2.845 / 40.22$ & $2.510 / 32.15$\\\midrule
Narrow STANCE ($0.54\text{M}$) & $10^5$ random steps & $\mathbf{0.620} / \mathbf{5.34}$ & $\mathbf{3.514} / \mathbf{24.43}$ & $\mathbf{3.133} / \mathbf{37.61}$ & $\mathbf{2.670} / \mathbf{43.04}$\\
Lumped base-wrench ($0.64\text{M}$) & $10^5$ random steps & $1.606 / 12.87$ & $9.155 / 90.35$ & $5.454 / 89.68$ & $6.567 / 71.53$\\
Wide MLP ($8.93\text{M}$) & $10^5$ random steps & $1.197 / 12.63$ & $7.096 / 103.3$ & $6.827 / 94.59$ & $4.243 / 49.90$\\\bottomrule
\end{tabularx}
\vspace{2pt}

{\setlength{\tabcolsep}{4.0pt}
\begin{tabularx}{\textwidth}{Xlrrrr}\toprule
\multicolumn{6}{l}{\emph{(b) 11-trajectory Taekwondo 32-step return scoring ($R_{\mathrm{cmd}}$ MAE, signed bias, Spearman $\rho$, and $R_{\mathrm{stab}}$ MAE)}}\\
Simulation-trained model & Pretraining budget & TKD $R_{\mathrm{cmd}}$ MAE & TKD $R_{\mathrm{cmd}}$ bias & TKD $R_{\mathrm{cmd}}$ $\rho$ & TKD $R_{\mathrm{stab}}$ MAE\\\midrule
Wide STANCE ($9.16\text{M}$) & $N = 10^6$ + Dyna & $\mathbf{0.0115}$ & $\mathbf{+0.0078}$ & $0.968$ & $0.1552$\\
Narrow STANCE ($0.54\text{M}$) & $N = 10^6$ + Dyna & $0.0149$ & $+0.0121$ & $0.973$ & $\mathbf{0.1477}$\\
Lumped base-wrench ($0.64\text{M}$) & $N = 10^6$ + Dyna & $0.0243$ & $+0.0229$ & $0.968$ & $0.1620$\\
Wide MLP ($8.93\text{M}$) & $N = 10^6$ + Dyna & $0.0287$ & $+0.0266$ & $0.950$ & $0.1492$\\
Analytical rigid-body only & Nominal URDF & $0.0615$ & $+0.0615$ & $\mathbf{0.982}$ & $0.1854$\\\midrule
Narrow STANCE ($0.54\text{M}$) & $10^5$ random steps & $\mathbf{0.0154}$ & $\mathbf{+0.0131}$ & $0.964$ & $\mathbf{0.1544}$\\
Lumped base-wrench ($0.64\text{M}$) & $10^5$ random steps & $0.0330$ & $+0.0330$ & $0.973$ & $0.1788$\\
Wide MLP ($8.93\text{M}$) & $10^5$ random steps & $0.0561$ & $+0.0561$ & $\mathbf{0.982}$ & $0.1554$\\\bottomrule
\end{tabularx}}
\end{small}
\end{table}

\subsection{Zero-Data Impedance Editing and Action-Gradient Audit}
\label{app:real_gains}
In Table~\ref{tab:app_real_gains}, three real-robot Taekwondo sequences vary deployed PD gains across a $25\times$ stiffness span relative to nominal simulation gains $K_p^{\mathrm{hip/knee/ankle}} = [40.2, 99.1, 28.5]\text{ N}\cdot\text{m/rad}$ and $K_d = [2.56, 6.31, 1.81]\text{ N}\cdot\text{m}\cdot\text{s/rad}$: \emph{soft} at $0.25{\times}K_p, 0.5{\times}K_d$ over $139$ windows, \emph{stiff} at $6.25{\times}K_p, 2.5{\times}K_d$ over $85$ windows, and \emph{asymmetric low-$K_d^{\mathrm{ankle}}$} \citep{he2025asap} at $K_p = [100, 200, 20]$ and $K_d = [2.5, 5.0, 0.1\text{--}0.2]$ over $113$ windows. Starting from zero-torque command guesses $a_t^{(0)} = q_{j,t}$ with $0.194\text{ rad}$ initial MAE across $216$ active-kick windows, $40$ Adam gradient steps through the world model recover hardware commands to $0.126\text{--}0.127\text{ rad}$ MAE in STANCE versus $0.131\text{ rad}$ in lumped base-wrench and $0.139\text{ rad}$ in the wide MLP, or $0.135$ versus $0.184\text{ rad}$ from $10^5$ random simulation steps.

\begin{table}[!htbp]
\caption{\textbf{Zero-data hardware PD-impedance editing on public G1 trajectories (\S\ref{sec:real_logs}).} Two-seed window-median $\operatorname{nMSE}_8$, $\operatorname{nMSE}_{32}$, and 8-step joint MAE ($\text{rad}$) for nominal gains (\emph{Nom.}) vs.\ deployed $(K_p, K_d)$ (\emph{Edited}; nominal control differs by $<10^{-5}$).}
\label{tab:app_real_gains}
\begin{small}
\centering\setlength{\tabcolsep}{0pt}\setlength{\aboverulesep}{0pt}\setlength{\belowrulesep}{0pt}\renewcommand{\arraystretch}{0.95}
\begin{tabular*}{\textwidth}{@{\extracolsep{\fill}}lllrrrr@{}}\toprule
Impedance regime & World model ($N{=}10^6$) & Gain mode & $\operatorname{nMSE}_8{\downarrow}$ & $\Delta\operatorname{nMSE}_8$ & $\operatorname{nMSE}_{32}{\downarrow}$ & Joint MAE$_8$\\\midrule
Soft ($0.25{\times}K_p$) & Wide STANCE ($9.16\text{M}$) & Nom.\ $\to$ Edited & $163.3 \to \mathbf{29.4}$ & $\mathbf{-81.7\%}$ & $480.7 \to 262.3$ & $0.442 \to \mathbf{0.183}$\\
$0.5{\times}K_d$ ($139$) & Narrow STANCE ($0.54\text{M}$) & Nom.\ $\to$ Edited & $146.8 \to 32.3$ & $-77.8\%$ & $422.9 \to \mathbf{258.8}$ & $0.411 \to 0.186$\\
 & Lumped base-wrench ($0.64\text{M}$) & Nom.\ $\to$ Edited & $157.2 \to 40.3$ & $-74.2\%$ & $372.9 \to 278.9$ & $0.423 \to 0.222$\\
 & Analytical rigid-body & Nom.\ $\to$ Edited & $225.1 \to 89.9$ & $-60.1\%$ & $1010 \to 686.4$ & $0.452 \to 0.289$\\
 & Wide MLP ($8.93\text{M}$) & Uneditable (Nom.) & $176.3$ & n/a & $404.7$ & $0.486$\\\midrule
Stiff ($6.25{\times}K_p$) & Narrow STANCE ($0.54\text{M}$) & Nom.\ $\to$ Edited & $12.66 \to \mathbf{5.43}$ & $\mathbf{-57.0\%}$ & $119.5 \to 86.5$ & $0.110 \to \mathbf{0.033}$\\
$2.5{\times}K_d$ ($85$) & Wide STANCE ($9.16\text{M}$) & Nom.\ $\to$ Edited & $12.62 \to 5.54$ & $-56.1\%$ & $121.8 \to 86.9$ & $0.109 \to \mathbf{0.033}$\\
 & Lumped base-wrench ($0.64\text{M}$) & Nom.\ $\to$ Edited & $12.24 \to 6.10$ & $-50.2\%$ & $110.6 \to \mathbf{85.8}$ & $0.108 \to 0.036$\\
 & Analytical rigid-body & Nom.\ $\to$ Edited & $14.40 \to 11.47$ & $-20.4\%$ & $509.2 \to 530.5$ & $0.118 \to 0.066$\\
 & Wide MLP ($8.93\text{M}$) & Uneditable (Nom.) & $13.11$ & n/a & $118.2$ & $0.111$\\\midrule
Asym.\ low-$K_d^{\mathrm{ankle}}$ & Wide STANCE ($9.16\text{M}$) & Nom.\ $\to$ Edited & $11.48 \to 13.49$ & $+17.5\%$ & $91.2 \to 65.0$ & $0.120 \to 0.073$\\
($113$; \citealp{he2025asap}) & Narrow STANCE ($0.54\text{M}$) & Nom.\ $\to$ Edited & $11.42 \to 12.96$ & $+13.5\%$ & $89.6 \to 68.4$ & $0.119 \to \mathbf{0.068}$\\
 & Lumped base-wrench ($0.64\text{M}$) & Nom.\ $\to$ Edited & $11.95 \to 11.95$ & $\mathbf{0.0\%}$ & $91.3 \to \mathbf{53.3}$ & $0.122 \to 0.077$\\
 & Wide MLP ($8.93\text{M}$) & Uneditable (Nom.) & $\mathbf{10.79}$ & n/a & $85.4$ & $0.112$\\\bottomrule
\end{tabular*}
\end{small}
\end{table}

\subsection{Cross-Gait Open-Loop Generalization After Short Real-Walking Fine-Tuning}
\label{app:real_adapt}
In Table~\ref{tab:app_real_adapt}, fine-tuning $N = 10^6$ simulation-pretrained models under Equation~\ref{eq:calibration} at learning rate $10^{-4}$ on $60\text{ s}$ of real-robot walking, alongside $120\text{ s}$ walking and $240\text{ s}$ combined walking-and-running controls, evaluates cross-gait open-loop generalization to $450$ held-out walking windows, $540$ unseen running windows, and $441$ unseen Taekwondo and stunt windows. Unconstrained offset parameter $\Delta c_z$ acts as an effective moment-arm slack variable ($+0.10\text{--}0.14\text{ m}$) absorbing unmodeled ankle/floor pitch bias rather than literal mass relocation, while freezing inertia residual scale $\alpha = 0$ changes 32-step $\operatorname{nMSE}_{32}$ by less than $1.9\%$.

\begin{table}[!htbp]
\caption{\textbf{Offline cross-gait open-loop generalization after short real-walking fine-tuning (\S\ref{sec:real_logs}, Figure~\ref{fig:adaptation}c).} Two-seed window-median $\operatorname{nMSE}_{32}$ from $N{=}10^6$ across adaptation durations and gradient-update steps on held-out real walking, unseen real running, and unseen Taekwondo/agile logs.}
\label{tab:app_real_adapt}
\begin{small}
\centering\setlength{\tabcolsep}{0pt}\setlength{\aboverulesep}{0pt}\setlength{\belowrulesep}{0pt}\renewcommand{\arraystretch}{0.98}
\begin{tabular*}{\textwidth}{@{\extracolsep{\fill}}lrrrrr@{}}\toprule
World model ($N{=}10^6$) & Zero-shot ($0$) & $60\text{ s}$ walk ($500$) & $60\text{ s}$ walk ($1.5\text{k}$) & $120\text{ s}$ walk ($500$) & $240\text{ s}$ walk+run\\\midrule
Wide STANCE ($9.16\text{M}$) & $\mathbf{4.09} / 15.47 / \mathbf{33.69}$ & $1.02 / 11.15 / 31.29$ & $1.14 / 14.53 / 32.59$ & $0.82 / 10.47 / 33.60$ & $0.97 / 5.64 / \mathbf{22.44}$\\
Narrow STANCE ($0.54\text{M}$) & $4.28 / 15.84 / 36.43$ & $1.00 / \mathbf{10.18} / \mathbf{28.28}$ & $1.10 / \mathbf{11.96} / \mathbf{26.84}$ & $0.89 / \mathbf{9.81} / \mathbf{26.87}$ & $0.98 / 5.84 / 25.60$\\
Lumped base-wrench ($0.64\text{M}$) & $4.45 / 15.31 / 37.04$ & $1.39 / 17.18 / 56.28$ & $1.32 / 18.22 / 62.92$ & $1.12 / 15.92 / 47.51$ & $1.29 / 6.74 / 36.37$\\
Wide MLP ($8.93\text{M}$) & $4.83 / \mathbf{13.29} / 46.66$ & $\mathbf{0.82} / 15.82 / 42.88$ & $\mathbf{0.91} / 18.39 / 40.31$ & $\mathbf{0.51} / 12.00 / 44.11$ & $\mathbf{0.53} / \mathbf{4.26} / 40.18$\\\bottomrule
\end{tabular*}
\end{small}
\end{table}
\end{document}